\documentclass[letterpaper,twocolumn,10pt]{article}

\usepackage{usenix-2020-09}
\usepackage{xurl}
\usepackage{graphicx}
\usepackage{subcaption}
\usepackage{booktabs}
\usepackage{array}
\usepackage{amsmath}
\usepackage{amsthm}
\usepackage{algorithm}
\usepackage{algpseudocode}

\usepackage{xspace}
\usepackage{multirow}

\newtheorem{definition}{Definition}

\newcommand{\meterprint}{\textsc{MeterPrint}\xspace}

\date{}

\title{\Large \bf \meterprint: Black-Box LLM Identification via\\
Token-Usage Side Channels}

\author{%
  {\normalfont Jiankai Jin \quad Xiangzheng Zhang \quad Zhao Liu \quad Wenzhuo Xu}\\
  {\normalfont Dongdong Yang \quad Deyue Zhang \quad Quanchen Zou}\\
  360 AI Security Lab\\
  {\normalfont\small\ttfamily jinjiankai@360.cn, zhangxiangzheng@360.cn, liuzhao3@360.cn, xuwenzhuo@360.cn}\\
  {\normalfont\small\ttfamily yangdongdong1@360.cn, zhangdeyue@360.cn, zouquanchen@360.cn}%
}

\begin{document}

\maketitle

\begin{abstract}
Commercial LLM access increasingly passes through resellers and routing layers,
and a client typically cannot be certain which LLM version serves an endpoint: 
it may serve the advertised version or silently substitute a cheaper one.
We formalize this problem as black-box LLM-version identification: given only 
ordinary API access, identify the exact LLM version behind an endpoint. We 
present \meterprint to address it. Unlike approaches that read
stochastic response text, \meterprint anchors identity in prompt-side token
counts, a signal that is stable under repeated queries and tied to the
supplier's own billing. A language fingerprint is computed from the prompt-side 
token counts returned for a fixed English paragraph and its Chinese translation. 
It narrows the endpoint to a small candidate set of LLM versions, typically 
within one LLM family. Five auxiliary evidence sources (e.g., reasoning-depth 
behavior) are then converted into scalar features for a classifier that ranks 
candidates within that set. On 56 real commercial endpoints spanning 11 LLM 
families and 42 LLM versions, \meterprint reaches 98.2\% exact-version accuracy. 
On 27 additional held-out endpoints serving versions in the reference database, 
it reaches 96.3\%. On each endpoint set, \meterprint matches or outperforms 
baselines based on full-response signatures, knowledge-boundary recall, and 
single-token output distributions; the baselines closest in accuracy spend about 
seven times as many API tokens or more. Every
error remains within the correct LLM family. To explain why the fingerprint
is informative of LLM identity, we train BPE tokenizers from scratch on 61 
Chinese/English corpus mixtures. Under two independent BPE algorithms, the 
fingerprint tracks the Chinese/English corpus ratio, indicating that it 
reflects the tokenizer's training-corpus language mix, an upstream choice made 
by the model developer.
\end{abstract}

\begin{figure}[!t]
\centering
\includegraphics[width=\columnwidth]{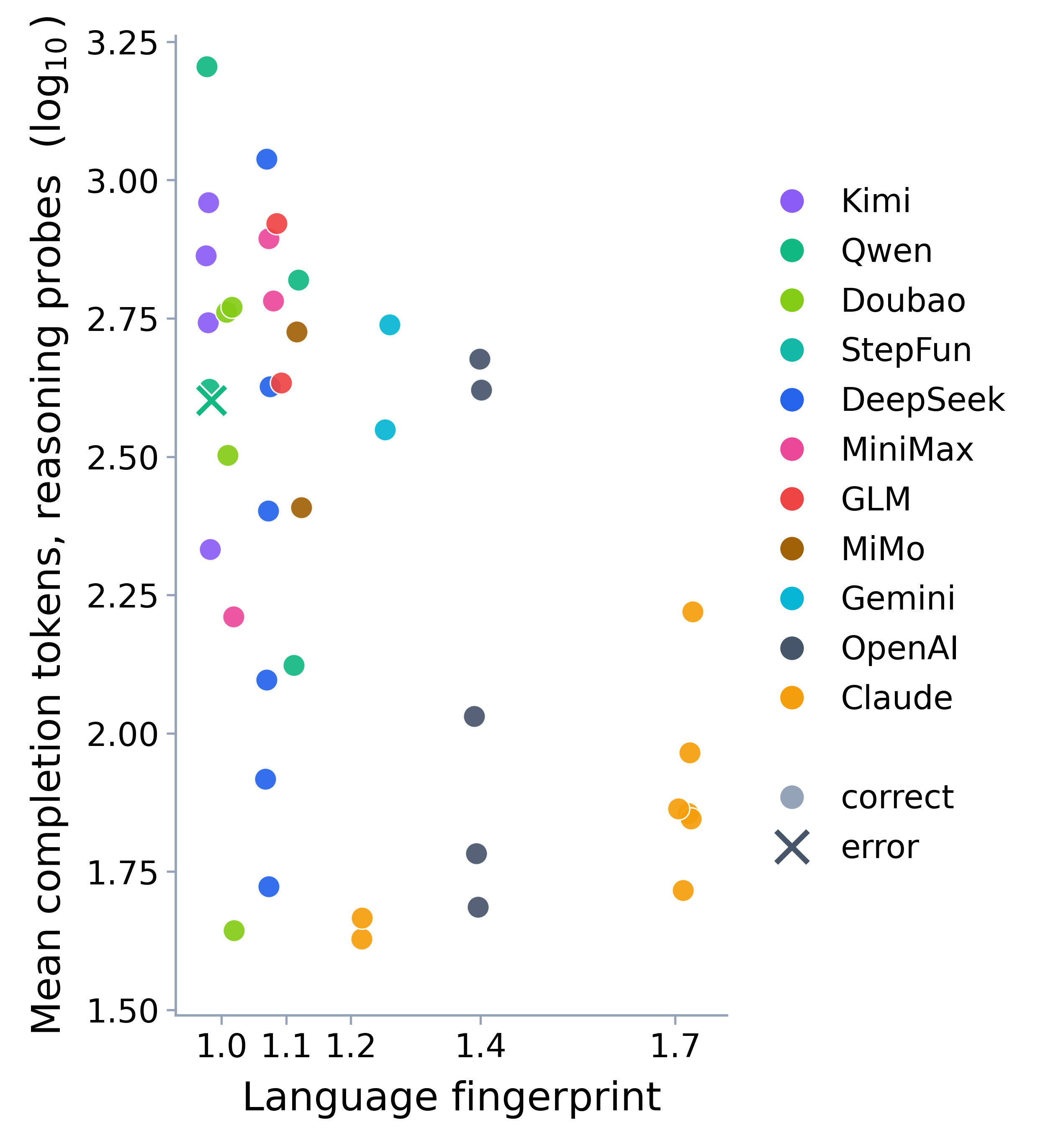}
\caption{
    Teaser view of \meterprint's two token-usage side channels. The horizontal
    axis shows the language fingerprint, i.e., the Chinese/English
    prompt-token ratio; the vertical axis shows the mean completion-token
    usage on the reasoning probes, on a log scale. The language fingerprint
    anchors the LLM family, while output-token usage provides one of the
    five auxiliary evidence channels used to separate sibling LLM versions within that
    family. Each point represents one LLM version; colors indicate LLM family, 
    circles indicate correct LLM-version identifications, and crosses indicate 
    errors. Using only black-box API access, \meterprint reaches 98.2\% accuracy 
    on 56 endpoints spanning 11 LLM families and 42 LLM versions.
}
\label{fig:teaser}
\end{figure}

\section{Introduction}

Commercial LLM access increasingly passes through intermediaries. Cloud
platforms (e.g., Amazon and Microsoft) host third-party models, aggregator
gateways (e.g., OpenRouter) resell dozens of providers, and applications
(e.g., GitHub Copilot~\cite{github2026autoselection}) route requests across
suppliers for cost or availability. The same advertised name (e.g., 
\texttt{claude-opus-4.7}) may therefore be reached through the model developer, 
a cloud-hosted replica, or a reseller. The client-facing contract is only a 
model name; nothing in the protocol proves which LLM version actually answered. 
This gap matters in practice: an endpoint may silently substitute a cheaper 
sibling version (e.g., \texttt{claude-opus-4.1}) or bill through an accounting 
stack different from the one its name implies, and measurements of deployed 
shadow APIs document such deceptive claims~\cite{zhang2026realmoney}.

This raises a concrete question: if a buyer pays for \texttt{claude-opus-4.7},
how can the buyer verify that the endpoint actually serves that version? A
procurement team validating a new supplier, a platform auditing its own
routing layer, or an application owner spot-checking a reseller faces the same
problem with only an ordinary API account in hand. As API customers, they
control the prompts they send, so the question is whether any such probe
carries a signal the supplier cannot cheaply rewrite. The naive answer, asking
the model what it is, is unreliable: prior work documents models that
confidently claim the wrong identity (e.g., open-source models impersonating
\texttt{GPT-4})~\cite{pasquini2025llmmap,li2024spartacus}. A wrapper can make
any endpoint self-report any persona at near-zero cost.

We study the resulting task as black-box LLM-version identification: given
only ordinary API access to an endpoint, identify the exact LLM version that
serves it. Exact-version resolution is what the practical question demands:
substitution within an LLM family is precisely the cheapest and least
detectable form of fraud, since a Haiku model answering under an Opus name
still sounds like Claude. It is also where identification is hardest: LLM
versions within an LLM family often share a tokenizer, a tool-call protocol,
and largely the same assistant persona, so signals that separate LLM families
go blind within one. A practical identifier hence needs to resolve sibling 
versions.

\meterprint approaches the problem coarse-to-fine. The coarse stage exploits a
side channel that, to our knowledge, prior fingerprinting
work~\cite{pasquini2025llmmap,xu2024instructional,fang2026kbf,alhazbi2025rhythm}
has not used as an identity fingerprint: the cross-lingual ratio of
prompt-side token counts in usage metadata. Unlike the stochastic and rewritable
response text, the usage record is stable under repeated queries and is a
quantity the supplier bills against, so masking it means misreporting the
supplier's own bills. On a fixed input, the reported prompt-token count is
a deterministic function of the serving stack's tokenizer and preprocessing, and 
tokenizers are known to encode different languages at systematically different
tokenization efficiencies~\cite{petrov2023language,ahia2023languages}. We probe 
each endpoint with one fixed English prompt and its Chinese parallel, take the 
ratio of Chinese to English prompt tokens, and call it the language fingerprint. 
This single number typically recurs as an identical value across suppliers of 
the same LLM version, and it sharply separates tokenizer lineages, which in turn
separate LLM families: on our 56-endpoint reference set, 42 LLM versions fall
into 21 fingerprint buckets.

The fine stage discriminates sibling candidates with auxiliary probes:
date-anchored factual knowledge, model meta information (e.g., self-reported
identity and context window), dedicated reasoning-depth
behavior, request-level API behavior, and cross-category token-usage behavior.
These channels are converted into scalar features, and a classifier
conditioned on the fingerprint match predicts the exact version inside the
matched candidate pool. A deterministic short-circuit resolves an endpoint
without the classifier when the matched bucket contains a single version or
when discrete evidence narrows the bucket to one candidate. Figure~\ref{fig:teaser}
previews the outcome: endpoints projected onto two billing-coupled usage
signals form version-distinguishing patterns.

The language-fingerprint probe pair also supports monitoring an endpoint over
time. Monitoring shows that the advertised contract can fail in ways a
one-shot identification would miss: an endpoint can rotate among in-family
versions within a day, so a single measurement can happen to look correct.

Our contributions are:
\begin{itemize}
\item We formalize black-box LLM-version identification for API endpoints,
      with a threat model grounded in the economics of model substitution.

\item We identify billing usage metadata as an identity side channel and
      introduce the language fingerprint, a cheap, deterministic,
      output-independent cross-lingual token-count signal. Masking this signal
      requires misreporting a quantity the supplier bills against. A
      controlled tokenizer-training study over 61 corpus mixtures and two BPE
      algorithms establishes the mechanism: the Chinese/English mix of the
      tokenizer's training corpus is a strong ordered driver of the
      fingerprint, making the fingerprint a readout of tokenizer lineage.

\item We design \meterprint as a coarse-to-fine identification system in which the language
      fingerprint anchors the candidate set and a classifier conditioned on
      the fingerprint match uses five auxiliary evidence sources to predict
      the exact version inside that set.

\item We evaluate \meterprint on a reference set of 56 real commercial
      endpoints spanning 11 LLM families and 42 LLM versions across
      first-party, cloud, and reseller suppliers, plus 27 held-out endpoints. 
      The classifier reaches 98.2\% and
      96.3\% exact-version accuracy on the two endpoint sets, respectively,
      and no error crosses an LLM family in either set. It matches or
      outperforms baselines based on full-response signatures,
      knowledge-boundary recall, and single-token output distributions; 
      the baselines closest in accuracy
      spend about seven times as many API tokens or more.

\item We also apply the language fingerprint to endpoint monitoring. A 24-hour monitor
      over selected endpoints surfaces departures from the advertised
      contract: stable mismatch on a sibling's fingerprint, intra-day rotation
      among in-family fingerprints, and one endpoint whose reported token
      counts no tokenizer could produce for the probe text. This last case
      points to the billing stack itself and is observationally consistent
      with the dual-accounting threat in our threat model.
\end{itemize}

\section{Related Work}

We situate \meterprint among work on LLM identification, black-box API
probing, deployment side channels, tokenization, and generated-text
provenance.

\paragraph{LLM identification.}
Prior work differs in the access it assumes and the signal it reads. 
White-box methods assume model ownership: instructional
fingerprinting~\cite{xu2024instructional} implants a confidential
$(\mathrm{key},\mathrm{response})$ pair via instruction tuning as an
ownership backdoor, which a paying API customer cannot deploy against an
endpoint whose weights it does not own. Black-box methods differ in the signal
they read. LLMmap~\cite{pasquini2025llmmap} reads response content: it
classifies the answering LLM version from output text on a handful of curated
queries. KBF~\cite{fang2026kbf} reads knowledge boundary: it probes numerical
recall near the edge of what the model knows and uses a
consistency test against a live reference endpoint to flag substitutions. 
One Token Is Enough~\cite{bruckner2026onetoken} reads single-token output distributions:
it repeatedly samples one-word answers to trivial prompts, such as naming a
random number, and matches the resulting empirical distributions against
per-model references. All three are output-side channels that a system
prompt, sampling change, or wrapper rewrite can perturb. A fourth
black-box signal is inter-token timing: Rhythm~\cite{alhazbi2025rhythm}
fingerprints the answering model from encrypted network traffic, but requires
a passive observation vantage point most API customers lack. \meterprint~reads
a fifth signal, prompt-side token counts from the usage record exposed to
customers and used by the supplier for billing.

Two complementary measurements motivate identification protocols. Real Money, 
Fake Models~\cite{zhang2026realmoney} audits 17 widely used shadow APIs and 
finds 45.83\% of fingerprint tests and 12.50\% of embedding-distance tests
inconsistent with the official endpoint. Identity
Confusion~\cite{li2024spartacus} surveys 27 LLMs and finds that 25.93\%
misstate their identity through hallucination, showing that self-reported
identity is not
a reliable identifier. \meterprint~anchors identification in the tokenizer
lineage before consulting any output-side or self-reported evidence, so no
auxiliary signal can introduce a candidate outside the fingerprint-defined
candidate pool (typically within one LLM family).

\paragraph{Black-box probing of ML APIs.}
A second line of work probes commercial ML APIs to recover hidden properties
of the systems behind them. Model extraction attacks reconstruct functional
copies of deployed classifiers from query--response
pairs~\cite{tramer2016stealing,orekondy2019knockoff}, and memorized training
data can be elicited from generative models through targeted
prompts~\cite{carlini2021extracting,carlini2023extractingdiffusion}. These
works share \meterprint's access model, a paying customer using the documented
interface and nothing more, but recover model functionality or training data;
\meterprint instead resolves the served LLM version.

\paragraph{Side channels in commercial LLM serving.}
The closest line of work treats deployed LLM services as observable systems
with exploitable side channels. These channels fall into three categories,
none of which targets version identity. Shared-cache timing lets one tenant
infer another's prompt in multi-tenant serving
stacks~\cite{wu2025kvcache,zheng2024inputsnatch} and supports auditing whether
a provider shares a prompt cache across users~\cite{gu2025auditing}.
Encrypted-traffic patterns leak response content and prompt
topic~\cite{weiss2024keylogging,mcdonald2025whisperleak}, and speculative
decoding adds data-dependent timing leaks of conversation topic, language, or
PII~\cite{carlini2024remotetiming}. API-exposed logit-side probes recover
model internals such as a hidden dimension or training-data
content~\cite{carlini2024stealing,debenedetti2024privacy}. These works recover
or audit properties of users' inputs, outputs, or model internals rather than
identifying which version answered. Debenedetti et
al.~\cite{debenedetti2024privacy} do use tokenizer behavior as a channel, but
to extract rare training data, not identity. The nearest signal to ours is 
token counting: Zhang et al.~\cite{zhang2024timewilltell} infer input 
attributes such as target language from output-token counts and response time. 
\meterprint~differs in both direction and target: it reads prompt-side counts, 
which are determined by the tokenizer and preprocessing, and recovers the 
serving LLM version rather than the input.

\paragraph{Tokenization as a model interface property.}
Subword tokenization is part of the model interface: the embedding table, the
context window, and usage accounting all operate over tokenizer IDs.
BPE~\cite{sennrich2016neural} and SentencePiece~\cite{kudo2018sentencepiece}
are standard, and because their learned vocabularies reflect training corpora,
multilingual tokenizers allocate coverage unevenly across scripts. Rust et
al.~\cite{rust2021good} show that tokenizer choice drives monolingual
performance for multilingual models, and Petrov et
al.~\cite{petrov2023language} and Ahia et al.~\cite{ahia2023languages}
document the resulting cross-lingual cost asymmetries in commercial APIs.
These works study tokenization as a source of cost and fairness variation;
\meterprint~uses the same phenomenon as an identity signal. Our
tokenizer-training study (Section~\ref{sec:tokenizer-study}) isolates the
cause: across two independent BPE algorithms, varying only the Chinese/English 
corpus mix produces an ordered shift in the language fingerprint.

\paragraph{Generated-text provenance.}
A related but distinct problem is: given a piece of already-generated text,
decide which model wrote it. Watermarking biases sampling so model-authored
text carries a detectable signature~\cite{kirchenbauer2023watermark}, with
systems deployable at production scale~\cite{dathathri2024synthid}, and
zero-shot detectors use probability curvature under an auxiliary language
model to separate model-generated from human text~\cite{mitchell2023detectgpt}. 
These methods answer ``did model $X$ write this passage?'' by inspecting 
outputs and require either developer cooperation to insert a watermark or 
query access to a scoring model. \meterprint~answers ``which version serves 
this endpoint?'' from billing usage metadata, without either requirement.

\section{Problem Formulation and Threat Model}
\label{sec:threat-model}

We now define the threat model and the identification task
\meterprint is designed to solve.

\paragraph{Parties.}
Three parties interact in commercial LLM serving. (1)~The model developer
trains and releases LLM versions. (2)~The supplier operates an API endpoint
that advertises a model name; suppliers range from the developer itself,
through cloud platforms hosting licensed replicas, to aggregator gateways and
resellers that re-expose other suppliers' endpoints behind a unified
interface. (3)~The client pays the supplier per token to access the advertised
model. Our protagonist is an auditor acting on the client's behalf: a
procurement team validating a new supplier, a platform monitoring its routing
layer, or the client itself. The auditor holds an ordinary, paying API account
and can send requests under prompting configurations of its choice.

\paragraph{Adversary.}
The party under test is the supplier. Its incentive is economic: serving a
cheaper LLM version under a more expensive name converts the price difference
directly into margin (e.g., a Haiku model answering under an Opus name still
sounds like Claude). We model four supplier behaviors. An honest supplier
serves the advertised version. A substituting supplier serves a different
version. A routing supplier switches backends dynamically, for example by load or
cost~\cite{chen2024frugalgpt,ong2025routellm}. A wrapping supplier serves 
the advertised model but interposes hidden system prompts, output filters, 
or a re-tokenizing accounting layer that alters usage reports. These 
behaviors compose: a reseller may simultaneously wrap and substitute.
We assume the supplier is economically or operationally rational but not
identification-aware: it deploys wrappers, substitutions, or dynamic routing
for cost or load-balancing reasons, not to defeat our specific probes. In
particular, we assume it does not forge usage metadata specifically to mimic
another model's token accounting.

\paragraph{Scope.}
We assume the supplier's billing infrastructure is not decoupled from the
reported usage field. A dual-accounting setup that bills internally on real
token counts but exposes faked ones on the client-facing API defeats the
billing-coupling argument, and only the behavioral channels in
Section~\ref{sec:system} would still constrain such an endpoint. Such an
identification-aware supplier sits outside our threat model: what this paper
targets is silent substitution behind an unmodified serving stack, not a
supplier that re-engineers its metering path to evade audits.
Section~\ref{sec:anomalies} reports one endpoint whose token counts include
values no tokenizer could produce for the probe text; whatever its cause, the
case shows that anomalous metering of this kind occurs in practice. We treat
identification under dual accounting as a stronger threat model for future
work.

A supplier that wants to defeat the language fingerprint
(Definition~\ref{def:language-fingerprint}) has two paths, and each either
fails on cost or amounts to the setup just excluded.
The first path is to change the tokenizer that actually feeds the model, so
that the fingerprint matches another LLM family. The
tokenizer is part of the model: every embedding, every cached prefix, and
every fine-tuned checkpoint already in service is indexed by the existing
vocabulary. Replacing it means retraining the underlying model, and it can
invalidate downstream caches, all to capture the marginal price gap between
advertised and substituted versions.

The second path keeps the real tokenizer but fakes the usage record. Because
the fingerprint is a ratio of two prompt-token counts, a convincing fake must
reproduce the advertised tokenizer's counts on both probes of the pair. The
supplier's choice then is who sees the fake and on which inputs. Faking only
for suspected auditors is exposed by comparison: two paying customers can
send the same prompt under the same advertised model and compare usage records.
Faking only on known probe text fails because the probe pair is chosen by the
auditor and can be replaced. What remains is faking uniformly, for every
customer and every input, which means running the advertised tokenizer beside
the serving one on every request. When the advertised tokenizer is public,
as for most open-weight families, the compute for that is small. When it is not,
the supplier can obtain counts for arbitrary inputs only from a service that
runs the tokenizer of the advertised model, paying per request or relying on a
rate-limited counting endpoint (e.g., Anthropic's token-counting
API~\cite{anthropic2026tokencounting}). Either way,
what the path amounts to is the dual-accounting setup excluded above.

\paragraph{Auditor capabilities.}
The auditor may send ordinary LLM API requests under prompting configurations
of its choice and observe complete responses: message content, tool-call
structures, finish reasons, and usage metadata. It has no access to logits,
weights, or network timing, and no control over hidden
system prompts or wrappers the supplier may apply. This is deliberately a
minimal practical access model: every API customer has it, no cooperation 
from the developer or supplier is required, and no traffic interception is
involved.

Because the auditor holds a paying API account, the prompting configuration
used for identification (the probe texts and the request parameters sent with
them) is part of the audit protocol, not environmental noise outside the
auditor's control. The task this paper addresses is therefore identification
under a fixed prompting configuration: the auditor fixes one configuration 
and reuses it for both reference construction and runtime evaluation. This places
\meterprint outside identification settings where the prompting configuration
is set by a downstream application owner and hidden from the end user, such as
third-party LLM-integrated chatbots and agent frameworks. Methods designed for 
those settings, such as LLMmap~\cite{pasquini2025llmmap}, must generalize across 
prompting configurations unseen during training or reference construction; that 
requirement suits their threat model but not ours.

\paragraph{Task.}
Let $\mathcal{M}$ be a reference set of LLM versions (e.g.,
\texttt{deepseek-v4-pro}, \texttt{claude-sonnet-4.6}), partitioned into LLM
families (e.g., DeepSeek, Claude). Given black-box access to an endpoint
$e$, the task is to output the exact version $V(e) \in \mathcal{M}$ that
serves it. We work in a closed-world setting: the version actually served is
assumed to be in $\mathcal{M}$. When the observed fingerprint cannot define a
reliable candidate pool, the system refuses with \textsc{Unknown}. The task
also assumes that the endpoint serves a single version over the audit window.
Under dynamic routing, $V(e)$ is not well defined; such endpoints are the
subject of the monitoring layer in Section~\ref{sec:anomalies} rather than
one-shot identification. Of the four supplier behaviors above, identification
therefore addresses honest and substituting suppliers directly, monitoring
addresses routing suppliers, and wrapping can affect either setting.
Our primary metric is exact LLM-version accuracy. As a diagnostic, we also report
LLM-family consistency, whether the predicted and actual versions belong to
the same family (e.g., \texttt{claude-opus-4.6} and \texttt{claude-opus-4.7}).

Ground truth requires care in this setting, because the only label available
without supplier cooperation is the advertised version, and the advertised
version is exactly the claim this paper treats as unverified. We resolve this
tension with a conservative scoring rule: an admission filter first
excludes anomalous endpoints (Section~\ref{sec:admission}), and for every admitted
endpoint, the advertised version is then used as the label unconditionally.
The two components divide the work: the admission filter keeps label error
empirically rare among admitted endpoints, and the unconditional rule fixes
every label before evaluation begins. Recalibrating a label on runtime 
evidence would replace the label with the method's own prediction, biasing the 
evaluation in the method's favor.

Given this task and scoring rule, the relevant evaluation split is along
endpoints. Reference construction records fingerprints and signatures for
labeled endpoints; evaluation either replays the same endpoints with fresh
executions of the same probes, or matches a held-out endpoint, not used in
reference construction, that serves a version already present in the reference
database.

\paragraph{Probes, signatures, fingerprints.}
A probe is a single API interaction with fixed input text and request
parameters. A signature is a vector of probe outcomes. A fingerprint is a
signature stable enough across suppliers and time to index identity in a
reference database. The reference database maps fingerprints and signatures
collected from labeled endpoints to LLM versions; identification matches a new
endpoint's observations against this database.

\section{The Language Fingerprint}
\label{sec:side-channel}

This section grounds the rest of the paper. We define the language fingerprint
and pin down what drives it.

\subsection{Constructing the Language Fingerprint}
\label{sec:token-fingerprint}

Commercial LLM APIs expose prompt-token counts because suppliers need them for
billing. On a fixed input and serving stack, the reported count is determined
by the stack's tokenizer and preprocessing; absent accounting drift, repeating
the same request yields the same count. This makes prompt-token counts a
repeatable, endpoint-side measurement.

\begin{definition}[Language fingerprint]
\label{def:language-fingerprint}
Fix a probe pair $(p_{\mathrm{en}}, p_{\mathrm{zh}})$ consisting of an 
English paragraph and its Chinese translation, together with the request 
parameters sent with them. For an endpoint $e$, let
$n_{\mathrm{en}}(e)$ and $n_{\mathrm{zh}}(e)$ denote the
\texttt{prompt\_tokens} values reported in $e$'s usage record when $e$ is
queried with $p_{\mathrm{en}}$ and $p_{\mathrm{zh}}$, respectively. The 
language fingerprint of $e$, under that fixed prompting configuration, is
\[
r(e) \;=\; \frac{n_{\mathrm{zh}}(e)}{n_{\mathrm{en}}(e)}.
\]
\end{definition}

\meterprint~uses the same fixed pair $(p_{\mathrm{en}}, p_{\mathrm{zh}})$
across all endpoints and reads the token counts directly from the usage field
in the API response. The construction requires neither access to the endpoint's
tokenizer or weights nor inspection of its output text. Fingerprint values are
therefore defined relative to the chosen probe pair: a different pair would
yield different absolute values. Because the usage record is what the
supplier bills the client against, masking $r(e)$ means falsifying the
endpoint's own bills; Section~\ref{sec:threat-model} analyzes the
feasibility of evading this signal and scopes the threat model accordingly.

\subsection{Mechanism: Training-Corpus Language Mixture Shapes the Fingerprint}
\label{sec:tokenizer-study}

$r$ is well-defined, but we have not yet shown what drives it.
We pin this down by training Byte-Pair Encoding (BPE) tokenizers from scratch, varying only the
language mixture of the tokenizer training corpus, and computing $r$ with the
same fixed Chinese/English probe pair.

\paragraph{Two BPE implementations.}
We repeat the controlled experiment with two independent BPE implementations:
SentencePiece BPE~\cite{kudo2018sentencepiece}, used in the tokenizer lineages
of Llama, DeepSeek, and Kimi, and HuggingFace ByteLevel
BPE~\cite{huggingfaceTokenizers}, representative of the GPT-2/3 byte-level BPE
lineage~\cite{radford2019language,brown2020language}. Using two independent
implementations makes it unlikely that the observed effect is an artifact of a
particular implementation.

\paragraph{Setup.}
We evaluate each tokenizer with the same Chinese/English probe pair that
\meterprint uses on real endpoints. Training corpora are drawn from the
HuggingFace \texttt{wikimedia/wikipedia} dataset, specifically the
\texttt{20231101.zh} and \texttt{20231101.en}
configurations~\cite{wikimediaWikipedia20231101}. We consider 61
Chinese/English character ratios, log-spaced from \(1{:}100\)
to~\(100{:}1\). For each ratio, we draw five independent mixture instances,
each containing 30M Unicode code points, and train one tokenizer on each
instance. Except for the language mixture, all training choices are held 
fixed within each BPE implementation: a 32k vocabulary budget,
implementation-specific normalization and byte-handling settings, and
special-token settings.

\begin{figure}[t]
\centering
\includegraphics[width=\linewidth]{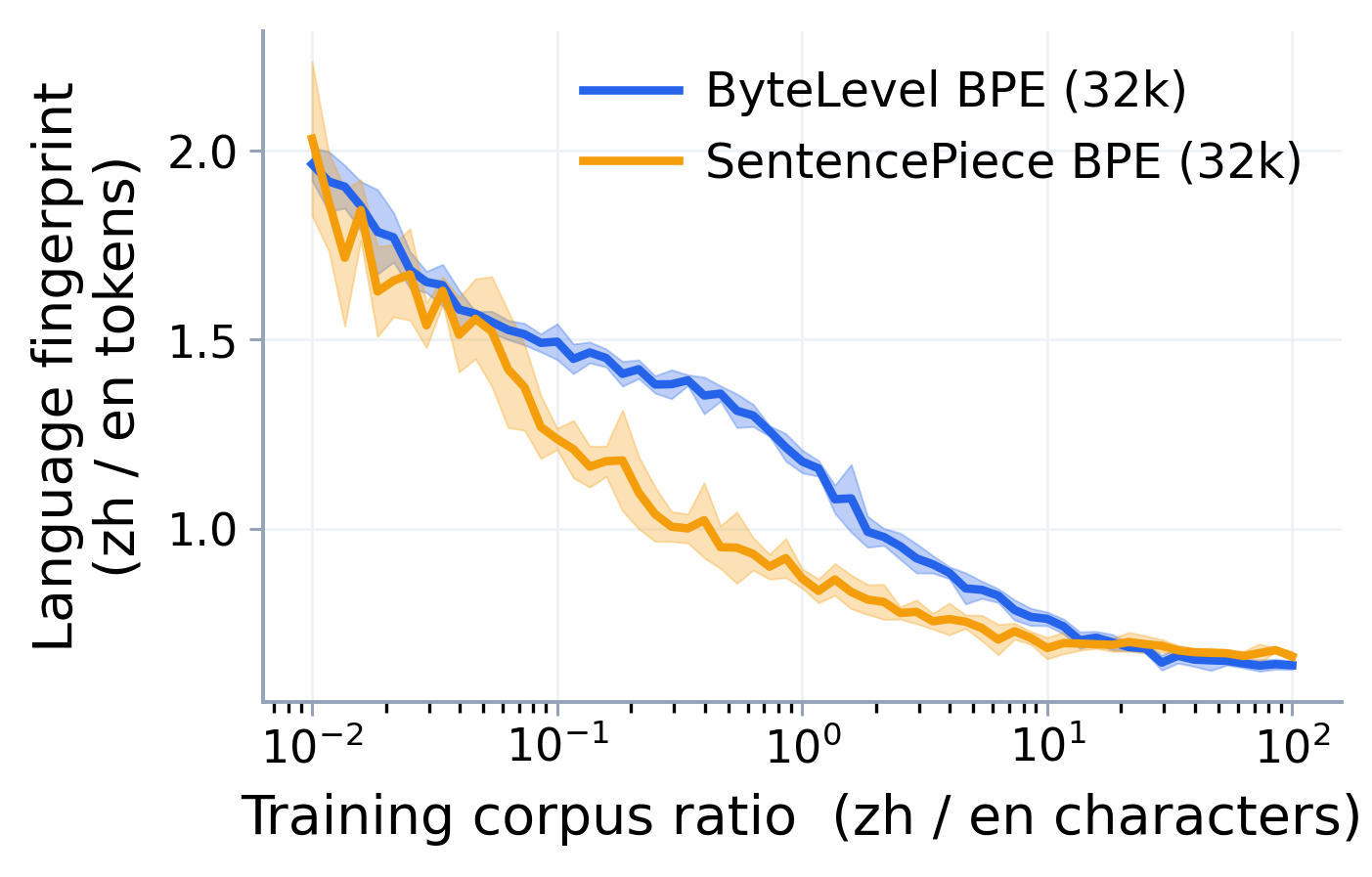}
\caption{
    Controlled tokenizer-training study. We train SentencePiece BPE and
    ByteLevel BPE tokenizers with 32k vocabularies over 61 Chinese/English
    character ratios, ranging from \(1{:}100\) to \(100{:}1\). For each ratio,
    we draw five independent corpus-mixture instances with 30M Unicode code
    points each. Curves show the mean \(zh/en\) language fingerprint, and
    shaded bands show one standard deviation across the five repeats. Both BPE
    implementations show the same ordered effect: as the Chinese share of the
    tokenizer training corpus increases, the fingerprint decreases.
}
\label{fig:tokenizer-curve}
\end{figure}

For both BPE implementations, the fingerprint decreases steadily as the
Chinese/English corpus ratio increases (Figure~\ref{fig:tokenizer-curve}). The
ByteLevel BPE fingerprint moves from 1.965 at \(1{:}100\), to 1.177 at
\(1{:}1\), and to 0.638 at \(100{:}1\); the Pearson correlation between
the \(\log_{10}\) corpus ratio and the fingerprint is \(-0.988\). The
SentencePiece BPE fingerprint moves from 2.032 to 0.868 and then to 0.661 over
the same ratios, with correlation \(-0.929\). The absolute curves differ:
ByteLevel BPE runs higher in the balanced and English-heavy regions, while
SentencePiece BPE drops faster as Chinese rises.

This is the mechanism evidence needed by the rest of the paper. The intuition
is simple: the more a language is represented in the tokenizer's training
corpus, the more coverage the learned vocabulary allocates to that language,
and the fewer tokens it tends to spend encoding a fixed paragraph in it. The
fingerprint, as a ratio of two token counts, therefore tracks the relative
language mixture of the tokenizer training corpus. Model developers choose this
mixture differently, so their tokenizers can encode the same probe pair at
different ratios; Section~\ref{sec:lineage-separation} reads this separation
off the commercial endpoints. The study does not claim that corpus mixture is
the only determinant: other choices, including the vocabulary budget, also
shift the absolute value. What it establishes is that the mixture is a strong
ordered driver, making the fingerprint a readout of tokenizer lineage. That
readout is what \meterprint uses to partition endpoints into lineages closely
associated with LLM families.

\subsection{LLM-Family Separation via Tokenizer Lineage}
\label{sec:lineage-separation}

We now measure the fingerprint on the 56 commercial endpoints. Tokenizers used
by English-centric LLM families spend more tokens encoding the Chinese probe,
so their fingerprints sit well above one: Claude 4.5/4.6 endpoints cluster
around 1.71--1.72, while Claude Opus 4.7/4.8 form their own buckets around
1.22. LLM families with stronger Chinese coverage sit closer to one or
slightly below it, such as DeepSeek around 1.07 and Kimi around 0.98.
Table~\ref{tab:language-ratio} lists every fingerprint bucket in the reference
database. The same bucket values recur across multiple suppliers, showing that
these readings are not one-off artifacts: the Claude 1.7234 bucket contains
five reference endpoints, the DeepSeek 1.0714 bucket eleven, and the Claude
1.7083 bucket four.

\begin{table}[t]
\centering
\scriptsize
\setlength{\tabcolsep}{3pt}
\renewcommand{\arraystretch}{1.12}
\begin{tabular}{@{}lllp{4.35cm}@{}}
\toprule
Fingerprint & LLM Family & Endpoints & LLM Versions \\
\midrule
0.9796 & Kimi     & 3  & k2.5; k2.6; k2.7-code \\
0.9800 & Kimi     & 2  & k2-thinking; k2.6 \\
0.9815 & Qwen     & 3  & qwen3.6-plus; qwen3.7-max; qwen3.7-plus \\
1.0079 & Doubao   & 1  & seed-1-6 \\
1.0132 & Doubao   & 2  & seed-2-0-lite; seed-2-0-pro \\
1.0192 & MiniMax  & 1  & M3 \\
1.0196 & Doubao   & 1  & 1-5-pro-32k \\
1.0545 & StepFun  & 1  & step-3.7-flash \\
1.0698 & DeepSeek & 2  & r1 \\
1.0714 & DeepSeek & 11 & v3.1; v3.2; v4-flash; v4-pro \\
1.0732 & DeepSeek & 1  & chat-v3 \\
1.0769 & MiniMax  & 2  & M2.5; M2.7 \\
1.0889 & GLM      & 3  & glm-5; glm-5.1 \\
1.1154 & Qwen     & 2  & qwen-plus; qwen3-235b-a22b \\
1.1200 & MiMo     & 2  & mimo-v2.5; mimo-v2.5-pro \\
1.2162 & Claude   & 2  & opus-4.7 \\
1.2174 & Claude   & 1  & opus-4.8 \\
1.2564 & Gemini   & 2  & gemini-3-flash; gemini-3.1-pro \\
1.3958 & OpenAI   & 5  & gpt-5.1; gpt-5.2; gpt-5.4; o3; o4-mini \\
1.7083 & Claude   & 4  & opus-4.6; sonnet-4.6 \\
1.7234 & Claude   & 5  & haiku-4.5; opus-4.1; opus-4.5; sonnet-4.5 \\
\bottomrule
\end{tabular}
\caption{
    Language-fingerprint buckets in the reference database, measured on 56
    commercial endpoints with the fixed English/Chinese probe pair. Each
    bucket groups endpoints with the same fingerprint value.
}
\label{tab:language-ratio}
\end{table}

Table~\ref{tab:language-ratio} shows both the strength and the limit of the
fingerprint. Sibling versions often share a tokenizer, so a fingerprint bucket
match can pin down the LLM family without naming the exact version:
1.3958 holds five OpenAI versions, 1.7234 holds four Claude 4.x versions, and
1.0714 groups DeepSeek V3.1, V3.2, V4-Flash, and V4-Pro. Another pattern 
is that the same LLM version can appear in adjacent buckets when served by 
different suppliers (e.g., \texttt{kimi-k2.6} appears in both $0.9796$ and
$0.9800$); we return to this in Section~\ref{sec:approximate-match-rationale}.

The separation between tokenizer lineages is not uniform. Chinese-heavy
lineages crowd the region just below and above one: Qwen at 0.9815 sits 
0.0019 from Kimi at 0.9796, and MiniMax at 1.0769 sits 0.0037 from
DeepSeek at 1.0732. In our reference data, exact bucket matches remain 
unambiguous, but the margins in this region are small enough that a drifted 
reading can land nearer another lineage than its own. This is why exact 
bucket match is the primary path in Algorithm~\ref{alg:identify}, why the 
approximate fallback keeps the three nearest buckets, 
and why we describe the resulting candidate pool as typically, not always, 
within one LLM family.

\paragraph{Why a ratio rather than a raw count.}
Under the fixed probe pair, the raw \texttt{prompt\_tokens} count of either
language is also repeatable, so a single-language count could serve as a
fingerprint in principle. We use the ratio because it survives production
serving stacks better. A wrapper that prepends a fixed template adds roughly
the same number of tokens to both probes, shifting each raw count by that
amount while moving the ratio far less; the adjacent \texttt{kimi-k2.6}
buckets above are consistent with such an offset, where a difference of a few
prompt tokens moves the fingerprint only from $0.9796$ to $0.9800$. Drift of
this size is what the approximate-matching fallback in \meterprint is designed
to absorb (Section~\ref{sec:approximate-match-rationale}). The ratio is also the
quantity the mechanism study of Section~\ref{sec:tokenizer-study} ties to the
tokenizer: it reads the vocabulary's relative coverage of Chinese against
English on a scale anchored at one, so its direction and distance from parity
directly reflect the corpus-mixture choice on which model developers visibly
differ in Table~\ref{tab:language-ratio}. A raw count has no such anchor.

\paragraph{Why one language pair is enough.}
A natural follow-up question is whether a third language could split a bucket
that \(zh/en\) leaves merged. In our sanity check, it does not: we translated
the same paragraph into Japanese and re-probed four representative buckets,
and the resulting \(ja/en\) ratios shift in absolute value but split none of
the four \(zh/en\) buckets (Appendix~\ref{app:japanese-sanity}). This suggests
that additional language fingerprints still read the same tokenizer vocabulary,
rather than providing an independent identity signal. We therefore use only
the Chinese/English pair in the \meterprint pipeline.

\section{The \meterprint System}
\label{sec:system}

\meterprint~runs in two stages. The language fingerprint
(Definition~\ref{def:language-fingerprint}) defines a candidate pool tied to
the endpoint's tokenizer lineage, typically within one LLM family. Auxiliary
channels then collect evidence to distinguish sibling versions within that
pool.

\subsection{Version-Discriminating Evidence}
\label{sec:version-evidence}

No auxiliary channel is trusted in isolation. Instead, the channels provide
complementary evidence for distinguishing LLM versions within the candidate
pool defined by the language fingerprint. Table~\ref{tab:evidence-overview} in
Appendix~\ref{app:probe-protocol} summarizes the auxiliary channels.

\paragraph{Factual knowledge.}
Sibling versions share a tokenizer but may differ in their training snapshots,
and that gap can appear on dated facts. The factual-knowledge module asks five
single-choice probes about widely reported events dated between March 2024 and
June 2025 (e.g., the U.S. president on February~1 2025). Each probe is repeated 
and majority-voted; if the answers are unstable, the corresponding field is 
marked missing.

\paragraph{Model meta information.}
This module probes three self-reported fields: model identity, maximum context
window, and knowledge cutoff. These fields can help distinguish candidates
within a fingerprint bucket (e.g., \texttt{gemini-3-flash} and
\texttt{gemini-3.1-pro} inside the $1.2564$ bucket report different context
windows), but they remain self-reports. Wrapper personas can make a DeepSeek
endpoint claim GPT-4, and cutoff-date answers may reflect a model's
self-description rather than actual recall; prior 
work~\cite{pasquini2025llmmap,li2024spartacus} documents unreliable identity 
self-reports at scale.

\paragraph{Reasoning depth.}
The reasoning-depth module runs six probes spanning code-review behavior, 
premise auditing, and small-arithmetic budget curves. Two probes contribute 
completion-token and reasoning-token depth metrics, while the remaining 
probes contribute discrete behavior signatures. This channel helps separate 
siblings whose reasoning behavior differs (e.g., \texttt{doubao-seed-2-0-pro} 
versus \texttt{doubao-seed-2-0-lite} inside the $1.0132$ bucket).

\paragraph{Request-level API behavior.}
Some distinguishing evidence lives outside the text channel. The API-behavior
module sends the same answer-only probe under two request variants: with
thinking disabled, and with thinking enabled while requesting reasoning
content. The observed status distinguishes endpoints that accept the
parameter, reject it as unsupported, return reasoning content, or silently
ignore the request. This behavior reflects route and wrapper as much as model
capability.

\paragraph{Usage behavior.}
Usage behavior is a derived channel that costs no extra API calls, read from
the same billing-mandated usage records as the language fingerprint, but on
the completion side. For each probe category above, \meterprint reads the mean
completion-token and reasoning-token usage from the responses already
collected and bins them into a per-category usage vector: sibling versions may
consume different token budgets across the same probe categories, even when
their answers are similar. Unlike the prompt-side fingerprint, completion-side
counts depend on sampling and configuration, so this channel corroborates
rather than anchors.

\subsection{Classifier Conditioned on the Fingerprint Pool}
\label{sec:classifier-ranker}

The language fingerprint sets the candidate pool via an exact or approximate
bucket match. The classifier then ranks only candidates inside that pool.

\paragraph{Conditional logistic model.}
For each candidate $c_i$ in the pool $B=\{c_1,\ldots,c_m\}$, \meterprint
converts the runtime evidence $E$ into a vector of scalar features
$x_i=\phi(c_i,E)$ and assigns
\begin{equation}
\label{eq:conditional-softmax}
P(c_i \mid B,E) =
\frac{\exp(w^\top x_i)}
{\sum_{c_j\in B}\exp(w^\top x_j)} ,
\end{equation}
where the weight vector $w$ is shared across candidates and learned from
reference snapshots (see Training below).
The predicted LLM version is $\arg\max_{c_i\in B} P(c_i \mid B,E)$.

We choose conditional logistic regression because it matches the structure of
the task and remains auditable. Identification is conditional on the language
fingerprint: once the token-usage side channel anchors the candidate pool to a
tokenizer lineage, the remaining problem is ranking sibling versions inside
that lineage, not classification over all LLM versions. A
conditional softmax over $B$ enforces this scope and prevents the classifier
from learning a global model-popularity prior. With only a small number of
endpoints per LLM version, a linear model is also less fragile
than a neural classifier. The linear classifier can
learn per-channel reliability while remaining easy to audit on individual
errors. Every coefficient $w_k$ traces back to a specific feature, and every
feature traces back to a specific probe outcome or API usage record.

\paragraph{Features.}
The classifier uses 35 scalar features grouped by evidence channel. Features
from factual knowledge, model meta information, reasoning depth, API
behavior, and usage behavior compare each channel's observations against the
candidate's reference records and encode the outcomes as match
indicators, counts, fractions, inverse ranks, and bounded or log-transformed
distances. A sixth group, reference support, encodes how much reference
evidence exists for the candidate. Its role is calibration: distance features
are less reliable for a candidate backed by a single reference endpoint than
for one corroborated by several suppliers, and these features let the
classifier discount accordingly. Raw self-reported identity strings, raw cutoff strings,
full answer vectors, raw API JSON, and candidate lists are never fed into the
classifier directly; every observation enters only through these scalar
summaries. Appendix~\ref{app:features} enumerates the feature list by group.

\paragraph{Training.}
The training data consists of evidence snapshots of the reference endpoints,
where one snapshot is a full evidence collection for one endpoint. Each
snapshot contributes one conditional training group: the candidate pool 
$B$ matched by the snapshot's language fingerprint; the feature vectors
$x_i=\phi(c_i,E)$ extracted from that snapshot's evidence for every candidate
$c_i\in B$; and a defined label, the endpoint's advertised LLM
version. We collect four independent snapshots per reference endpoint, so the
56 reference endpoints yield 224 training groups. We standardize features over
all candidate rows in these groups and fit $w$ by minimizing the group-wise
negative log likelihood with light regularization; groups whose pool is a
singleton carry no ranking information and are excluded from the fit. At
runtime, the same feature extractor is applied to fresh evidence, and the
trained classifier predicts the LLM version by taking the \(\arg\max\) over
$B$.

\subsection{Adjudication}
\label{sec:adjudication}

Adjudication turns the collected evidence into an LLM-version
prediction. The language fingerprint first defines the candidate pool. An
exact fingerprint match yields the candidates in the matched bucket; if no
exact match exists, an approximate match within the threshold yields the 
union of candidates in the three nearest fingerprint buckets
(Section~\ref{sec:approximate-match-rationale} explains why this tolerance is
needed). If neither condition holds, the system returns \textsc{Unknown}.
Within the resulting pool, a deterministic short-circuit handles cases where
no learned ranking is needed (e.g., the pool contains a single LLM version).
Otherwise, the classifier of Section~\ref{sec:classifier-ranker} scores every
candidate and outputs the top-scoring one.

Algorithm~\ref{alg:identify} states the full identification pipeline at
inference time. The reference database $\mathcal{D}$ provides $K$ fingerprint
buckets, the $k$-th holding a reference fingerprint value $r_k$ and a
candidate set $C_k$; $\tau$ is the fingerprint approximation threshold, and
$\mathrm{Top3}(r)$ denotes the indices of the three buckets whose reference
values are nearest to $r$. $\mathrm{HardRule}(\cdot)$ is the multi-evidence
intersection described below, and $f_\theta$ is the trained conditional
logistic classifier of Section~\ref{sec:classifier-ranker}:
$f_\theta(c \mid B, E)$ is the conditional probability of
Equation~\eqref{eq:conditional-softmax}, scored over the pool $B$ the
fingerprint has matched.

\begin{algorithm}[t]
\caption{\meterprint identification at inference time}
\label{alg:identify}
\begin{algorithmic}[1]
\Require endpoint $e$; reference DB $\mathcal{D} = \{(r_k, C_k)\}_{k=1}^K$;
threshold $\tau$; hard rule $\mathrm{HardRule}$;
classifier $f_\theta$
\Ensure predicted LLM version, or \textsc{Unknown}
\State $r \gets r(e)$ \Comment{Definition~\ref{def:language-fingerprint}}
\If{$\exists\, k^\star : r = r_{k^\star}$}
    \State $B \gets C_{k^\star}$;\ \ $\mathrm{exact} \gets \mathrm{True}$
\ElsIf{$\min_k |r - r_k| \le \tau$}
    \State $B \gets \bigcup_{k \in \mathrm{Top3}(r)} C_k$;\ \ $\mathrm{exact} \gets \mathrm{False}$
\Else
    \State \Return \textsc{Unknown}
\EndIf
\If{$\mathrm{exact}$ \textbf{and} $|B| = 1$}
    \State \Return the sole element of $B$ \Comment{singleton short-circuit}
\EndIf
\State $E \gets \textsc{ProbeAuxiliary}(e)$ \Comment{Section~\ref{sec:version-evidence}}
\If{$\mathrm{exact}$ \textbf{and} $\mathrm{HardRule}(B, E) = \{v\}$}
    \State \Return $v$ \Comment{multi-evidence intersection}
\EndIf
\State \Return $\arg\max_{c \in B}\ f_\theta(c \mid B, E)$
\end{algorithmic}
\end{algorithm}

\paragraph{Deterministic short-circuit.}
The short-circuit fires only when the language fingerprint exactly matches a
reference bucket and the exact LLM version can be decided without a learned
classifier:
\begin{itemize}
\item Singleton bucket: when the matched bucket contains exactly one LLM
      version, output that version.
\item Multi-evidence intersection: when the bucket contains multiple
      candidates, output a single candidate only if factual knowledge, model
      meta information, and API behavior collectively narrow the bucket to the
      same single version. These three sources enter the hard rule because
      each produces a discrete within-bucket candidate set.
\end{itemize}

The two rules sit at different points of Algorithm~\ref{alg:identify}: the
intersection consumes the auxiliary evidence and saves only the classifier
step, while the singleton branch returns before \textsc{ProbeAuxiliary}, so an
implementation that probes lazily can identify a singleton-bucket endpoint at
the cost of the fingerprint probe pair alone.

\section{Experiments}
\label{sec:experiments}

We now evaluate \meterprint's LLM-version identification
and compare its accuracy and cost against three baselines.

\subsection{Endpoint Admission}
\label{sec:admission}

Before either evaluation pool is formed, the audit pipeline excludes endpoints
whose language fingerprint or deployment configuration falls outside the
reference support for the advertised version, or whose fingerprint fails to
remain stable across replays. The reference support is anchored on endpoints 
whose advertised label we have independent reason to trust: first-party APIs 
(e.g., Kimi k2.5 from Moonshot), large cloud platforms (e.g., GPT-5.1 from 
Microsoft), and cross-supplier agreement, where several independent endpoints 
serving the same advertised version report the same reference values
(Section~\ref{sec:lineage-separation}). 

The admission filter excludes 32 endpoints across our surveyed supplier 
landscape. The exclusions fall into four classes: 
in 10 cases the observed fingerprint lands exactly on the reference value 
of a different LLM version; in 17 cases the fingerprint falls outside every 
reference bucket; in 2 cases the fingerprint is unstable across replays of 
the same probe; and in the remaining 3 the fingerprint matches the advertised 
bucket but the deployment configuration is inconsistent with every reference 
for the advertised version. Appendix~\ref{app:admission-classes} gives a 
concrete example of each class.

\subsection{Setup}

The reference set contains 56 commercial LLM endpoints covering 11 LLM families 
and 42 LLM versions, spanning first-party APIs, cloud-hosted deployments, and 
aggregator resellers. The held-out set contains 27 commercial LLM endpoints 
covering 7 LLM families and 20 LLM versions already present in the reference 
set. None of these endpoints is used in reference construction: each pairs a
version in the reference database with a supplier that does not serve that
version in the reference set, and 10 of the 27 come from suppliers entirely
absent from it. We score each endpoint against its advertised version under 
the conservative scoring rule of Section~\ref{sec:threat-model}: predictions 
that depart from the advertised name are charged as errors.
The classifier is trained on four independent evidence snapshots of the 56
reference endpoints. In evaluation, LLM-version identification is based on a
fresh replay over either the 56 reference endpoints or the 27 held-out endpoints.

We reuse the same prompting configuration (probe texts and request parameters)
across reference construction and evaluation. Per Section~\ref{sec:threat-model},
this is the intended design choice under the audit threat model. The
approximate-match tolerance of Section~\ref{sec:adjudication} is set to 1.0
in all experiments.

\subsection{Main Results}

The language fingerprint anchors every endpoint to an LLM family
containing the true LLM version on both the reference and held-out splits,
in every case through an exact bucket match: the approximate-match fallback
of Section~\ref{sec:adjudication} is never exercised in either split.
On the reference split, the deterministic short-circuit of
Section~\ref{sec:adjudication} resolves 14 of the 56 endpoints: 10 through
singleton buckets and 4 through the multi-evidence intersection; the
remaining 42 endpoints are adjudicated by the classifier. On the held-out
split, the deterministic short-circuit resolves 8 of the 27 endpoints:
6 through singleton buckets and 2 through the multi-evidence intersection;
the remaining 19 endpoints are adjudicated by the classifier.
The short-circuit achieves 100\% accuracy on the endpoints it resolves.

The full \meterprint pipeline reaches $55/56$ (98.2\%) on the reference 
split and $26/27$ (96.3\%) on the held-out split. 
The held-out split targets the deployment case we care about most: an endpoint
advertises a known LLM version, but this supplier--version pairing was not
observed during reference construction. The single error in the held-out split 
occurs after the fingerprint stage, when the auxiliary evidence is used to 
rank siblings inside the correct bucket; Section~\ref{sec:error-analysis} 
examines this endpoint in detail.

As a comparison to the conditional logistic regression classifier, we also
evaluate LLM adjudicators over the same candidate pool and
evidence (Appendix~\ref{app:aggregator}). The adjudicator is sensitive to the
underlying LLM, with accuracy ranging from 91.1\% to 94.6\% on the reference split and
from 81.5\% to 88.9\% on the held-out split. Even with a much larger model, 
it is less accurate than the task-specific classifier.

\subsection{Accuracy and Cost Comparison with Baselines}

\begin{figure}[t]
\centering
\includegraphics[width=\linewidth]{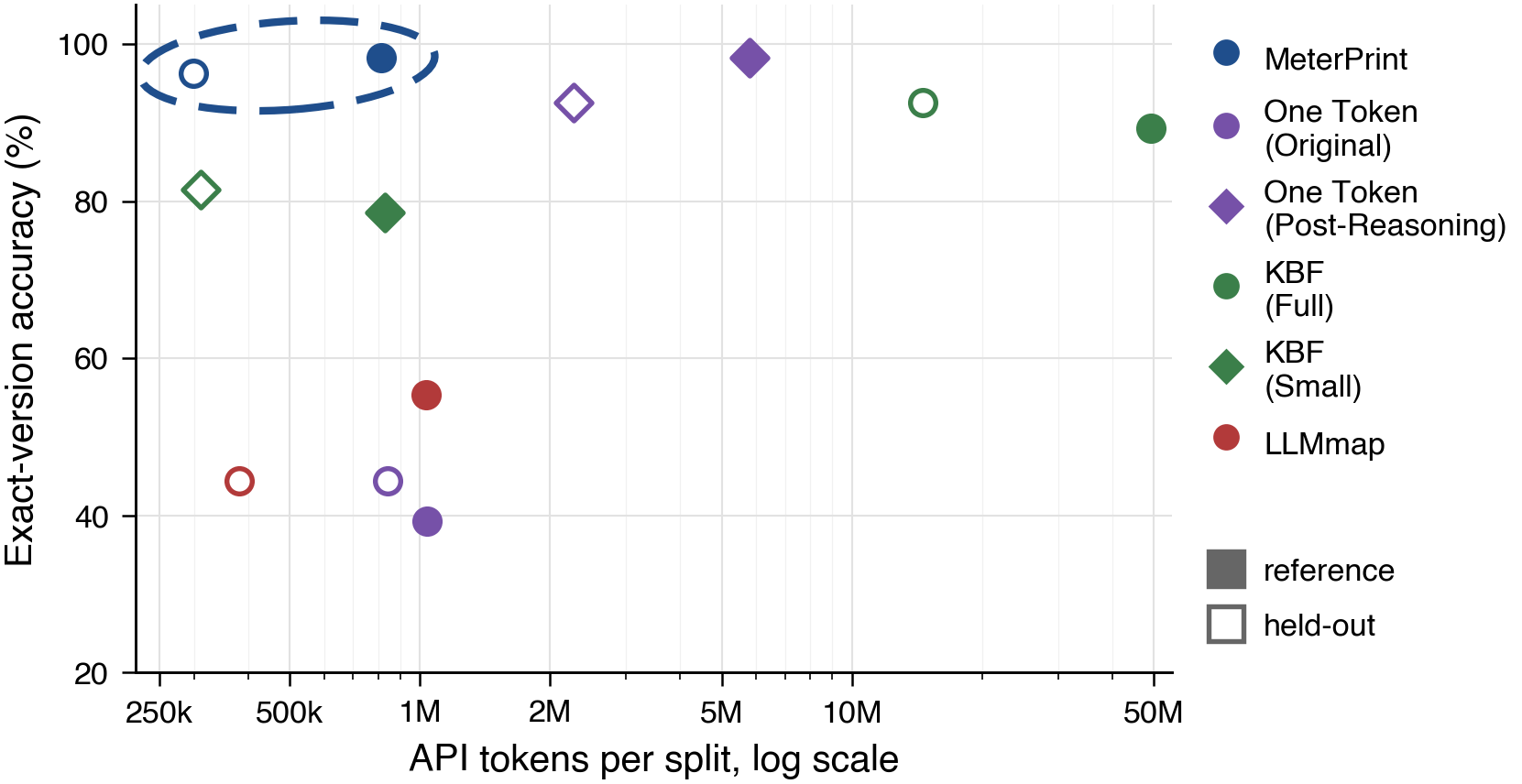}
\caption{
    LLM-version identification accuracy versus API-token cost.
    Cost is the sum of prompt and completion tokens across all
    endpoints in a split; all accuracies are endpoint-level.
    The dashed ellipse highlights \meterprint's two points.
}
\label{fig:baseline-cost-accuracy}
\end{figure}

We compare \meterprint with three black-box baselines.
LLMmap~\cite{pasquini2025llmmap} represents fingerprinting from
full-response signatures. Under its ``Fingerprinting-known-LLM (ii) Not Used 
in Training'' setting, the pretrained open-set feature extractor stays fixed, 
templates are built for the reference LLM versions from five prompting 
configurations, and evaluation uses five held-out prompting configurations 
per endpoint. LLMmap scores each configuration separately, so we aggregate 
to align with the endpoint-level accuracy of the other methods: the five 
top-1 predictions vote on the endpoint identity, tied counts are broken by 
the lexicographic order of template labels, and configurations that fail are 
dropped from the vote. Tied pluralities are common, occurring on 16 of the 56 
reference endpoints and 10 of the 27 held-out endpoints, indicating unstable
predictions on both splits.

KBF~\cite{fang2026kbf} represents knowledge-boundary probing. Its original
protocol is a claimed-version SAME/DIFF audit against a live reference
endpoint, so evaluating it as a closed-set exact-version identifier requires
an adaptation. We collect one answer vector on each reference endpoint to
form an offline reference database, substituting for the live reference
required by the original protocol, and identify a runtime endpoint by
nearest-neighbor matching of its answer vector against that database. We
report two probe budgets. KBF Full uses all 4,359 released probes. KBF
Small uses 12 questions from each of the 16 released reference-probe files, 
192 probes in total, with token cost matching \meterprint's on both splits.

One Token Is Enough~\cite{bruckner2026onetoken} represents fingerprinting
from single-token output distributions. We use its
10 one-word tasks in four languages (English, Russian, Chinese, and Arabic),
querying each of the 40 task--language cells 15 times at temperature 1. A cell
is usable when at least 10 valid one-word answers survive normalization.
Enrollment distributions are pooled by LLM version, and an endpoint is
identified by one-nearest-neighbor matching under mean Jensen--Shannon
divergence, averaged over the cells usable for both the endpoint and the
reference template and requiring at least 32 such common cells.
Every request asks the API to disable reasoning, but some production
endpoints do not honor this request, so we report two variants. One Token
Original preserves the released direct-answer channel: a deterministic
20-request screen rejects an endpoint when at least 30\% of its replies
show reasoning; rejected endpoints abstain and count as
errors. One Token Post-Reasoning is a pragmatic extension
that strips the separately returned reasoning trace and normalizes only
the final answer.

Figure~\ref{fig:baseline-cost-accuracy} plots LLM-version identification
accuracy against API-token cost, so a method is better the further it sits
toward the upper left. \meterprint reaches $55/56$ (98.2\%) on the reference
split using 814,595 API tokens and $26/27$ (96.3\%) on the held-out split
using 299,498 API tokens. Across the two splits, One Token Post-Reasoning
is the baseline closest in accuracy: it ties \meterprint at $55/56$ on the
reference split and reaches $25/27$ (92.6\%) on the held-out split, 
one more endpoint error than \meterprint, but spends 5,791,863 and 2,265,254 API tokens,
7.1 and 7.6 times \meterprint's cost. One Token Original reaches $22/56$ (39.3\%) 
and $12/27$ (44.4\%) using 1,040,355 and 842,270 tokens. KBF Small, whose
budget is chosen to match \meterprint's cost, reaches $44/56$ (78.6\%) and
$22/27$ (81.5\%) at 829,948 and 311,495 API tokens: \meterprint
is 19.6 and 14.8 percentage points more accurate. KBF Full narrows the 
accuracy gap to $50/56$ (89.3\%) and $25/27$ (92.6\%), 8.9 and 3.7 percentage 
points below \meterprint, but spends 49,136,625 and 14,606,021 API tokens, 
60.3 and 48.8 times \meterprint's cost. LLMmap reaches $31/56$ (55.4\%) and 
$12/27$ (44.4\%) using 1,031,917 and 382,665 API tokens, spending 1.27 and 
1.28 times as many tokens as \meterprint for accuracy lower by 42.8 and 51.9 
percentage points.

The figure uses the same accounting boundary for all methods and variants.
Accuracy is computed once per endpoint, and API-token cost counts only the
runtime collection matched against an already constructed reference.
One-time construction costs are excluded throughout.

Beyond aggregate accuracy, the error shape differs qualitatively across the
methods. After endpoint-level voting, LLMmap makes 25 mistakes on the
reference split and 15 on the held-out split; 8 and 2, respectively, cross an
LLM-family boundary, so its errors concentrate on sibling versions,
especially within Claude and DeepSeek. KBF has no comparable family anchor
in this adaptation. KBF Small makes 12 errors on the reference split and
5 on the held-out split, of which 6 and 2 cross an LLM-family boundary.
KBF Full cuts the errors
to 6 and 2, of which 2 and 0 cross a family boundary. One Token Original
produces a prediction for 22 of 56 reference endpoints and 14 of 27
held-out endpoints; all 22 reference predictions and 12 of the 14 held-out 
predictions are exact. Post-Reasoning removes this applicability bottleneck: 
it predicts every endpoint, and 55 of 56 reference and 25 of 27 held-out 
predictions are exact. Every prediction from either One Token variant stays 
within the true LLM family.

\meterprint's classifier errors, by contrast, remain inside the matched
fingerprint bucket by construction. The language fingerprint pre-partitions
the candidate space along tokenizer lineage, so the classifier can only choose
among same-tokenizer siblings. Anchoring on the language fingerprint turns
errors into within-family version ambiguities rather than the broader
cross-family mistakes observed for LLMmap and both KBF budgets.

\subsection{Ablation}

To assess which auxiliary channels matter, we mask one feature group at a time
and evaluate the same trained classifier (Appendix~\ref{app:ablation}).
Masking factual knowledge produces the largest drop on the reference split
and, tied with usage behavior, the largest drop on the held-out split. Masking
API behavior has the smallest overall effect. The channels are complementary:
no single auxiliary channel explains the classifier's accuracy on its own.

\subsection{Error Analysis}
\label{sec:error-analysis}

\begin{figure}[t]
\centering
\begin{subfigure}{\columnwidth}
\centering
\includegraphics[width=0.78\linewidth]{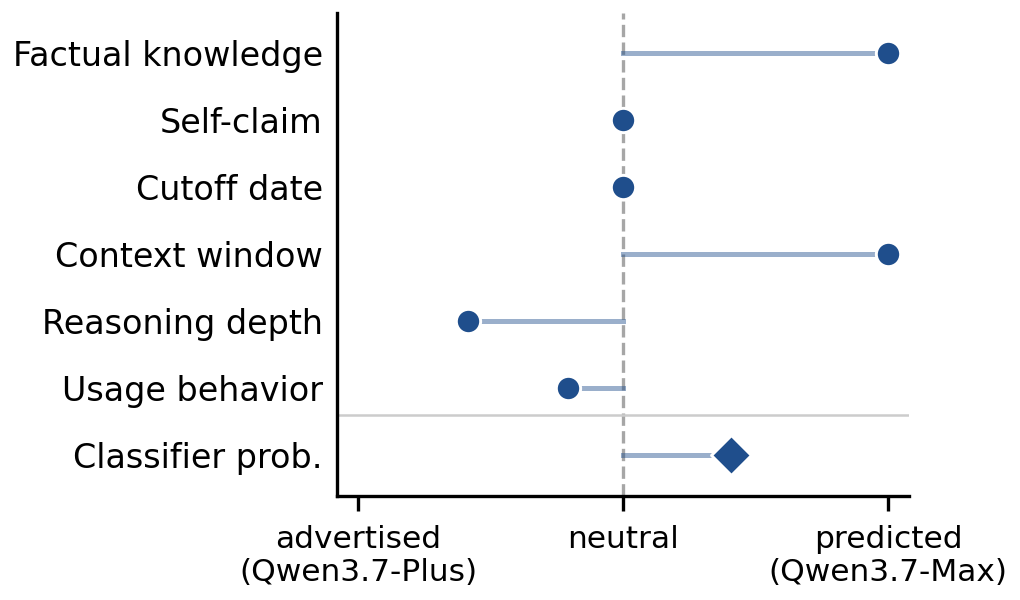}
\caption{Reference-split error}
\label{fig:error-evidence-lean-reference}
\end{subfigure}
\\[0.6em]
\begin{subfigure}{\columnwidth}
\centering
\includegraphics[width=0.78\linewidth]{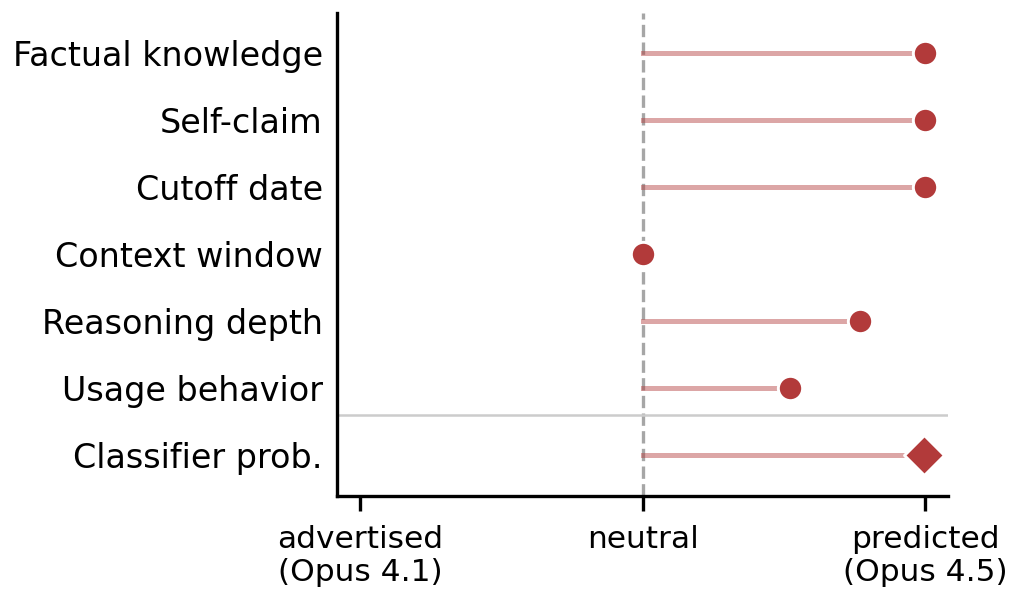}
\caption{Held-out-split error}
\label{fig:error-evidence-lean-heldout}
\end{subfigure}
\caption{
    Per-channel evidence lean for the two classifier errors. Each channel is
    projected onto a single axis between the advertised version (left) and the
    version \meterprint predicts (right). For distance channels the lean is
    $d_{\text{adv}}/(d_{\text{adv}}+d_{\text{pred}})$, where each $d$ is the
    distance to that version's reference; for count channels it is the
    fraction of matches favoring the predicted version; and for binary match
    channels it is $0$, $0.5$, or $1$. In all cases, values toward the right
    indicate evidence favoring the predicted version. The projection is for
    readability only.
}
\label{fig:error-evidence-lean}
\end{figure}

\meterprint makes two errors in total, one on each split, and both occur in
the classifier stage: each is a within-bucket confusion between same-tokenizer
sibling versions. Figure~\ref{fig:error-evidence-lean} shows, channel by
channel, whether each endpoint's evidence sits closer to the advertised
version or to the version \meterprint predicts, and the two cases differ
sharply in what the evidence supports.

On the reference split, \texttt{alibaba/qwen/qwen3.7-plus} is predicted 
as \texttt{qwen/qwen3.7-max} inside the Qwen 0.9815 bucket
(Figure~\ref{fig:error-evidence-lean-reference}). The channels disagree 
with each other: factual knowledge and the context-window report favor
\texttt{qwen3.7-max}, while reasoning depth and usage behavior sit closer 
to the advertised \texttt{qwen3.7-plus}. The classifier's weighting resolves 
this conflict toward the wrong sibling, at probability $0.690$ against 
$0.292$ for the advertised version.

The held-out-split error is qualitatively different
(Figure~\ref{fig:error-evidence-lean-heldout}). On
\texttt{supplier-f6a6/claude-opus-4.1}, every channel that separates the two
versions leans toward \texttt{anthropic/claude-opus-4.5}, and none pulls back
toward the advertised version; the classifier predicts Opus 4.5 at probability
$0.976$, with the advertised Opus 4.1 ranking last of four candidates at
$0.002$. On every observable channel, this reseller endpoint behaves like Opus
4.5, not the Opus 4.1 it advertises. The conservative scoring rule of
Section~\ref{sec:threat-model} charges this prediction as an error, since the
advertised name is the label; read against the substitution threat the same
rule is designed around, it is a signal, not a mistake, and it is consistent
with the newer-sibling switching pattern documented on another
\path{supplier-f6a6/claude-sonnet-4-5} endpoint in Section~\ref{sec:anomalies}.

\section{Endpoint Monitoring}
\label{sec:anomalies}

\begin{figure*}[t]
\centering
\begin{minipage}{0.49\textwidth}
\centering
\includegraphics[width=\linewidth]{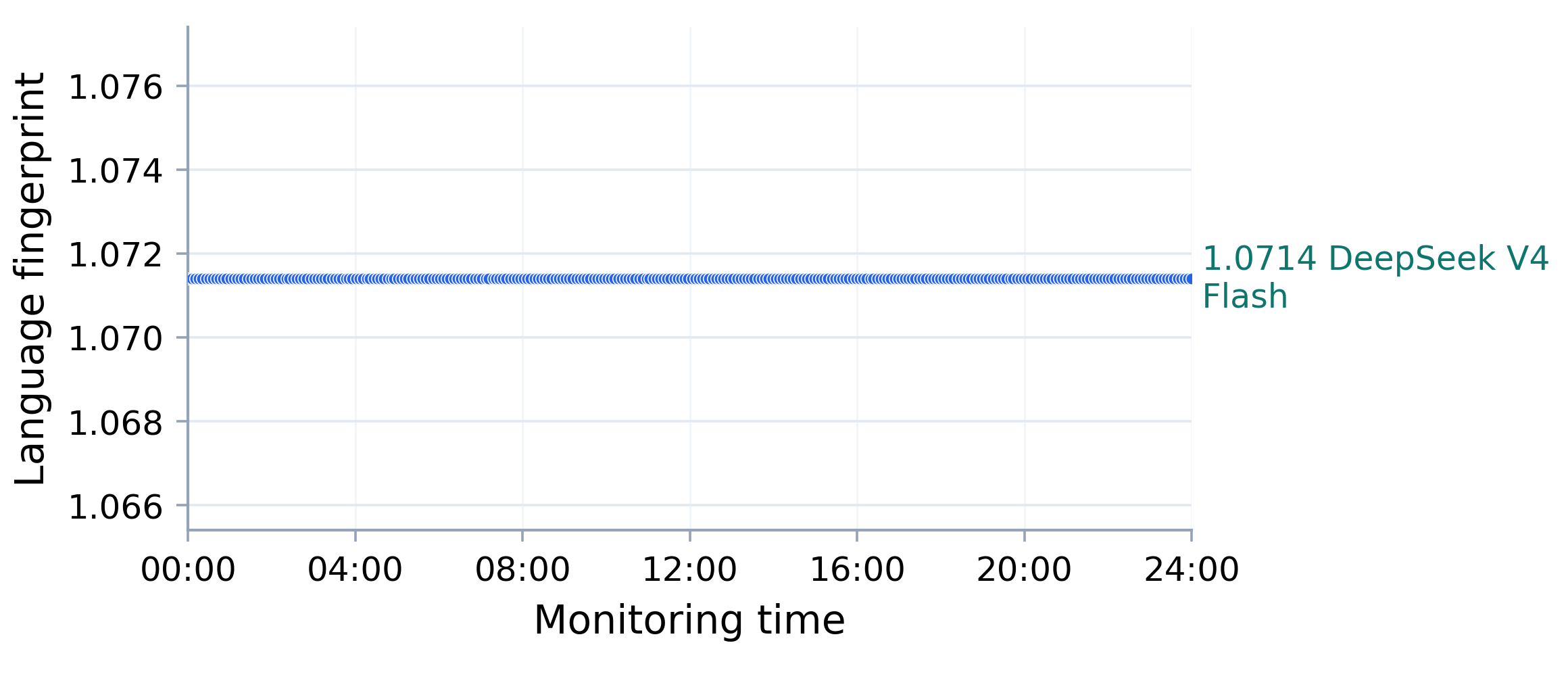}
\small (a) Stable clean
\end{minipage}
\hfill
\begin{minipage}{0.49\textwidth}
\centering
\includegraphics[width=\linewidth]{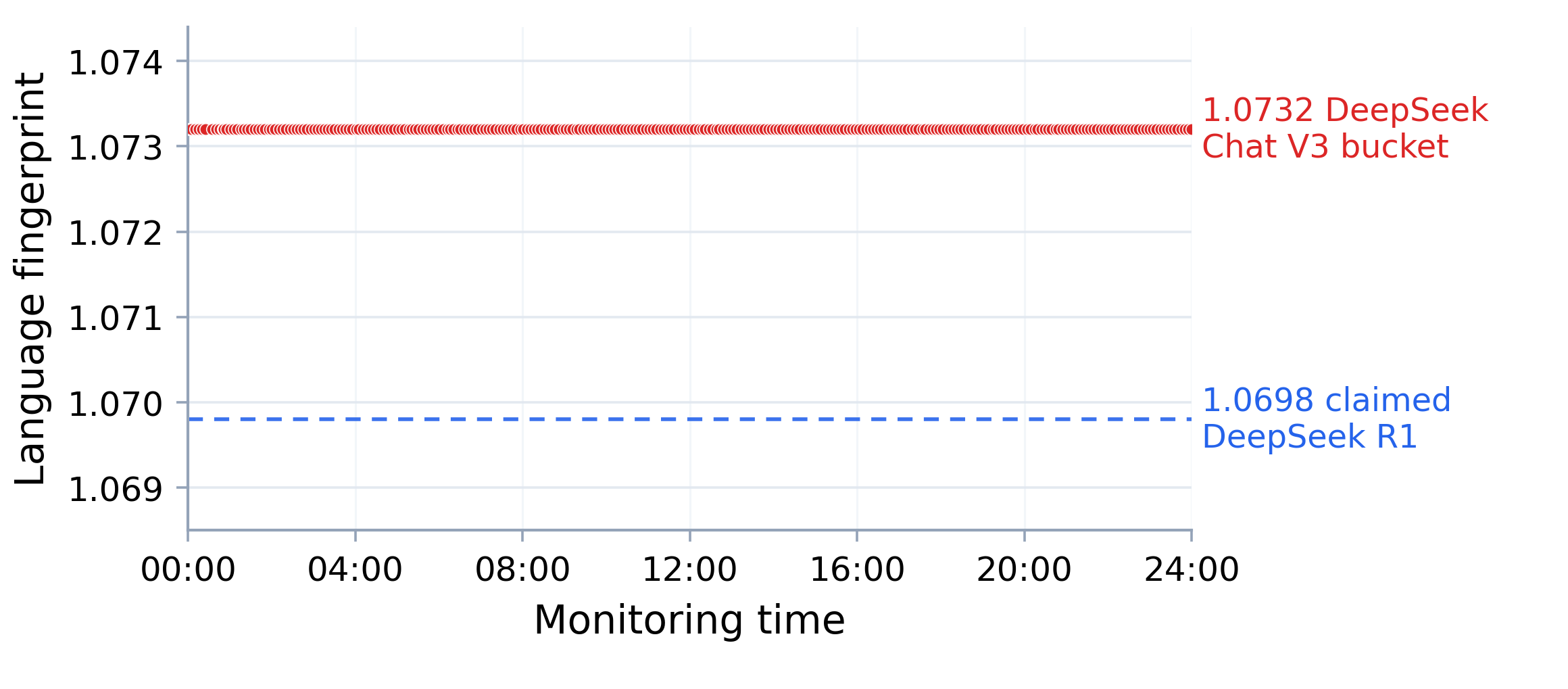}
\small (b) Stable claimed-version mismatch
\end{minipage}
\\[0.6em]
\begin{minipage}{0.49\textwidth}
\centering
\includegraphics[width=\linewidth]{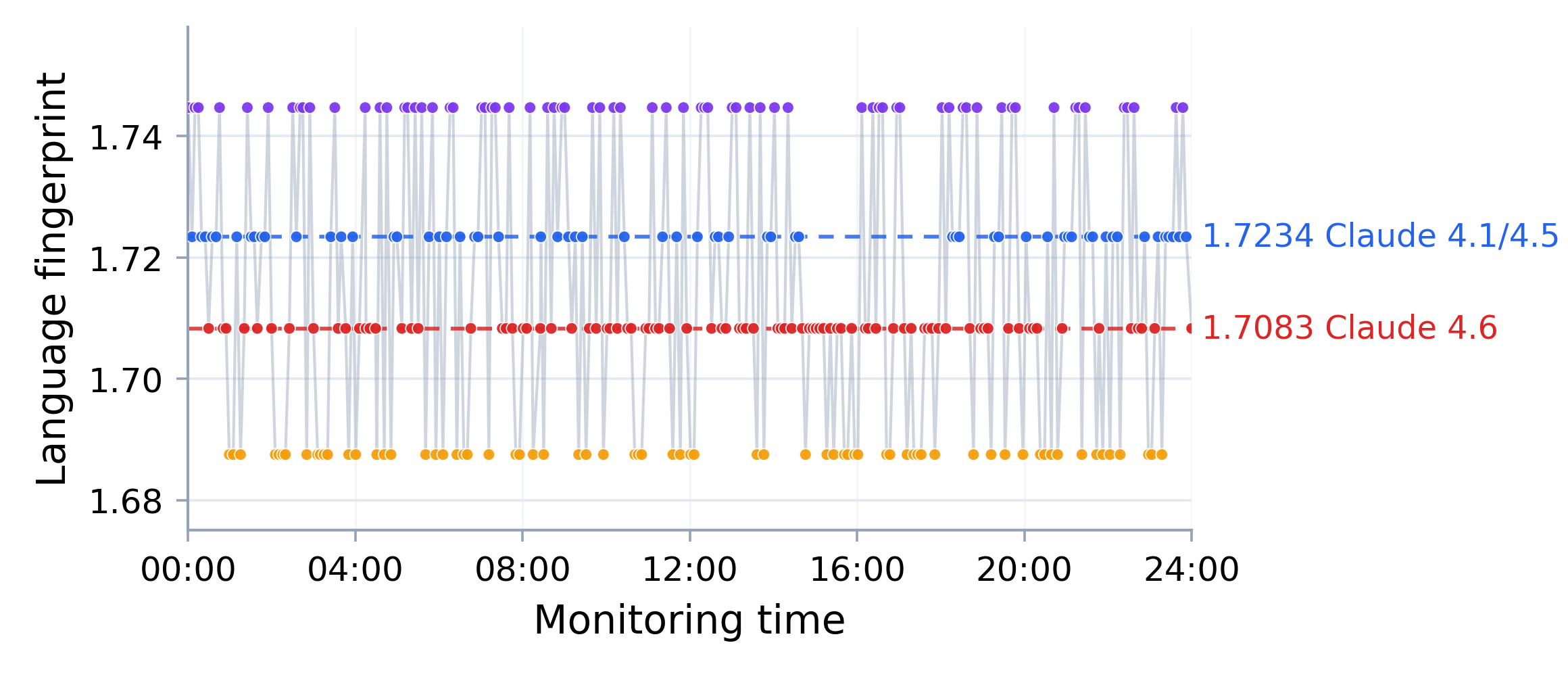}
\small (c) In-family sibling switching
\end{minipage}
\hfill
\begin{minipage}{0.49\textwidth}
\centering
\includegraphics[width=\linewidth]{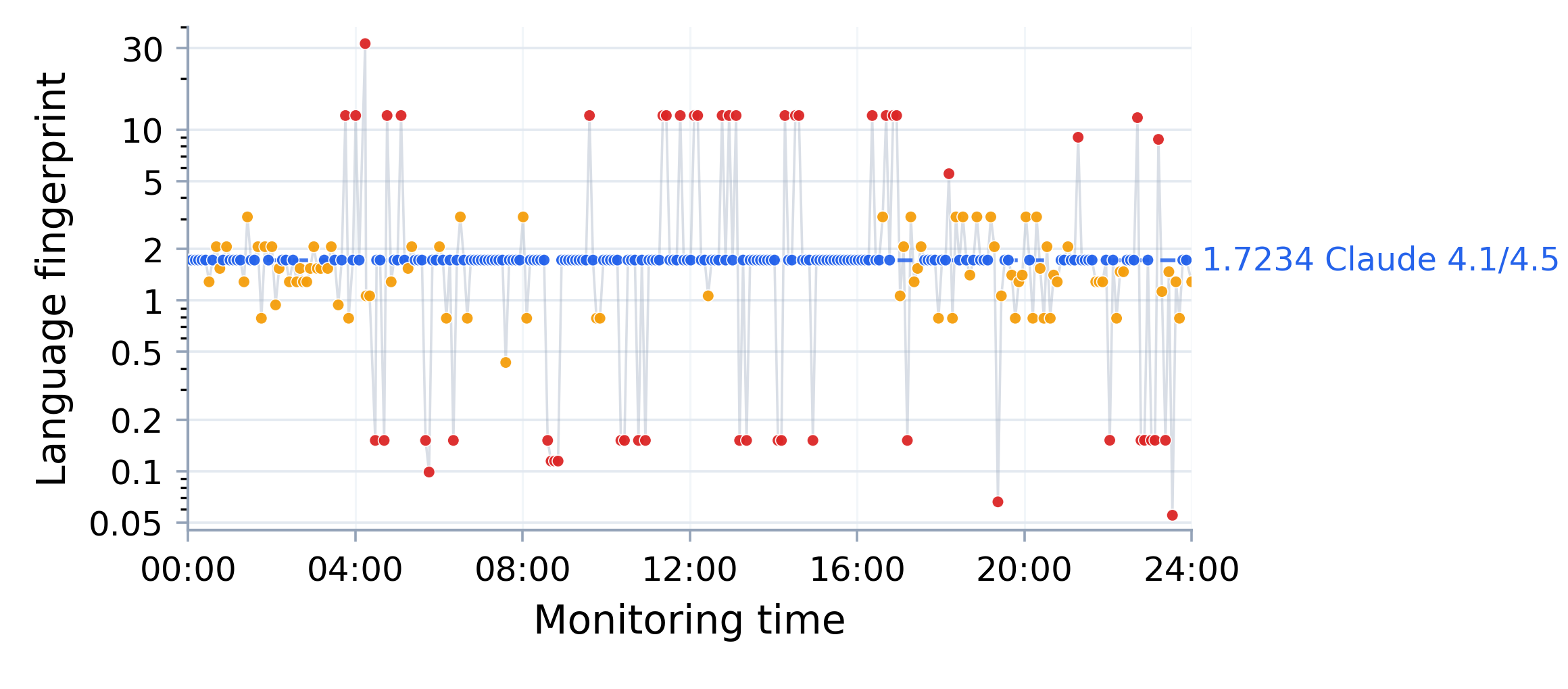}
\small (d) Extreme accounting anomaly
\end{minipage}
\caption{
    24-hour language-fingerprint monitoring of four endpoints. Panel~(d) uses a
    log-scaled y-axis to accommodate outliers.
}
\label{fig:monitoring}
\end{figure*}

The identification results in Section~\ref{sec:experiments} rely on the
supplier's advertised contract being stable: a fresh
replay is treated as representative of the endpoint. This assumption can fail
in deployment. To test it, we run a 24-hour monitor on selected endpoints,
sampling the same Chinese/English probe pair from Section~\ref{sec:side-channel} 
every five minutes for 288 scheduled samples per endpoint. Each request uses 
temperature zero, \texttt{top\_p}=0.95, and \texttt{max\_tokens}=1024. 
Monitored endpoints are drawn from those flagged by the admission screening
of Section~\ref{sec:admission}, plus one admitted endpoint as a positive
control. We observe four representative cases: a stable clean endpoint, a 
stable claimed-version mismatch, in-family sibling switching, and an extreme
accounting anomaly. The last case is the one the billing-coupling argument of
Section~\ref{sec:threat-model} flags as hardest. Figure~\ref{fig:monitoring}
shows one endpoint per case. In every case, all 288 paired measurements complete
successfully: the serving layer remains healthy while the usage reports
diverge.

\paragraph{Stable clean endpoint.}
\texttt{deepseek/deepseek-v4-flash} is the positive control. All 288 samples
return 1.0714, the DeepSeek V3.1/V3.2/V4 reference bucket, matching the
advertised contract without drift.

\paragraph{Stable claimed-version mismatch.}
All 288 samples from \path{supplier-f690/deepseek-r1} return 1.0732, the
\texttt{deepseek-chat-v3} reference bucket, whereas the advertised DeepSeek R1
reference is 1.0698. The endpoint is therefore reproducible at the fingerprint
level, just not against the version it advertises. It is one of the ten
bucket-mismatch contracts excluded by the admission filter
(Section~\ref{sec:admission}).

\paragraph{In-family sibling switching.}
\path{supplier-f6a6/claude-sonnet-4-5} is unstable in identity: 
its 288 samples split across four discrete
fingerprints, with only 61 on the advertised
Claude 4.1/4.5 bucket (1.7234), 87 on the Claude 4.6 bucket (1.7083), and the
rest on two nearby non-reference values. Notably, the one alternate that
matches a reference bucket is a newer sibling of the advertised version, the
opposite direction from the cheaper-sibling substitution our threat model
centers on. We cannot attribute a cause from the fingerprint alone; what the
monitor establishes is that the endpoint does not preserve a single identity
within~the~day.

\paragraph{Extreme accounting anomaly.}
\path{supplier-2dac/anthropic/claude-haiku-4-5-20251001} is qualitatively
different: 155/288 samples land in the normal Claude 4.1/4.5 bucket at 1.7234,
while the remaining 133 span 23 additional fingerprints, reaching ratios as
extreme as 31.9362 and 0.0552. No tokenizer processing the probe text can
reach such ratios: a Chinese paragraph cannot legitimately consume 32 times more,
or 18 times fewer, tokens than its English parallel. This rules out ordinary
tokenizer routing alone and points at the billing channel itself,
observationally consistent with the dual-accounting threat flagged in
Section~\ref{sec:threat-model}.

\medskip

The four cases together show that a commercial endpoint can deviate from its
advertised contract along multiple axes.

\section{Discussion}
\label{sec:discuss}

\subsection{Multiple Fingerprints per LLM Version}
\label{sec:approximate-match-rationale}
Large fingerprint deviations place an endpoint outside every reference bucket, 
but small deviations between suppliers of the same LLM version need not be
adversarial: they can be the accounting footprint of the wrapper each supplier
puts in front of the model. Table~\ref{tab:language-ratio} contains a concrete
instance. The official Kimi endpoint \texttt{moonshot/moonshotai/kimi-k2.6}
reports fingerprint $0.9796$, while the same version served through Microsoft
Azure reports $0.9800$. The gap is a handful of prompt tokens on the same
probe, consistent with a small wrapper-side accounting offset (e.g., a hidden
system-message header) that the official endpoint does not apply. Both
fingerprints are already registered as buckets in our reference database.
What the example establishes is a mechanism: supplier-side wrappers can shift
the fingerprint of the same LLM version by a small amount. By that mechanism,
a supplier not yet in the reference database may land at a nearby but not
identical fingerprint, for which exact matching would return \textsc{Unknown}.
Approximate matching to the three nearest reference buckets when no exact
bucket applies (Algorithm~\ref{alg:identify}) is what lets the pipeline 
absorb this kind of wrapper drift.

\subsection{Why Version-Level Identification Is Hard}
\label{sec:why-hard}

What an endpoint exposes at the API boundary is not a pure property of the
underlying LLM. The route and wrapper around the model can shape observable
behavior without changing the weights: what default reasoning budget
the supplier applies and what system prompts or personas sit between the
caller and the model. The now-prevalent practice of
distillation~\cite{hinton2015distilling,xu2024kdsurvey}
can mislead in another way: it can transplant one model's visible behavior
(e.g., self-reports) onto another, so output-side evidence can converge on
the version the served model was distilled from rather than the version
actually running.

\subsection{Limitations}
\label{sec:limitations}

Two boundaries of our evaluation deserve statement. First, the task is
closed-world: every admitted endpoint serves a version in the reference set,
and covering a new version requires a reference endpoint serving it, a
requirement shared with other LLM identification
methods~\cite{pasquini2025llmmap,fang2026kbf}; when no official endpoint
(e.g., Moonshot's \texttt{moonshot/moonshotai/kimi-k2.6}) is available,
establishing a trustworthy reference may take several independent
endpoints corroborating one another, as our reference support already does
for third-party suppliers (Section~\ref{sec:admission}). Second, the
evaluation covers 56 and 27 admitted endpoints for the reference split and 
held-out split respectively, so each error moves a split's
accuracy by roughly two to four percentage points.

\section{Conclusion}

The identity of a commercial LLM endpoint is usually read off what the
endpoint says. Wrappers can rewrite what it says at zero marginal cost, and
both prior fingerprinting work and the endpoints we survey provide examples.
\meterprint takes a different view: the identity signal that resists rewriting
is the one the supplier is already committed to for a business reason (i.e., 
the prompt-token count). This signal is a quantity the supplier bills against, 
so its cross-lingual ratio is anchored in the supplier's own billing record. 
The tokenizer-training study points to what that ratio reflects: the 
training-corpus language mix that marks a tokenizer lineage. On this footing, 
family assignment becomes cheap for the auditor, while faking it requires
the supplier to misreport the very quantity it bills its clients on.
Output-behavior probing retains its usefulness for separating 
near siblings under a shared tokenizer.

In the wild, \meterprint's family anchor holds: across the 56
reference endpoints and the 27 held-out endpoints, no error crosses
an LLM family; every mistake stays inside the tokenizer lineage it belongs to.
In monitoring, the same channel surfaces anomalies that output-based
identifiers cannot see, including one endpoint whose reported token counts are
physically inconsistent with the probe text and cannot be explained by
ordinary tokenizer routing, pointing instead to the billing stack itself.

Two challenges remain open. Distinguishing sibling versions inside a shared
tokenizer is still a probe-design problem that no single output signal
resolves. A supplier that runs dual accounting, billing internally on real
token counts while reporting fake ones on the client-facing API, also steps outside
the coupling our primary channel relies on: for advertised models whose
tokenizer is public, the computational cost of a second tokenizer pass is
low, and against such an identification-aware supplier only
the behavioral channels remain as identity evidence. Both point to the same
broader program. Whenever a commercial LLM API is contractually committed to a
quantity, that quantity is a candidate identity signal, and the strength of
the resulting audit is set by the cost the supplier would have to pay to lie
about it.

\appendix
\section*{Ethical Considerations}

\meterprint~probes commercial LLM endpoints without their operators'
cooperation, so we discuss measurement conduct, affected parties, and dual
use.

\paragraph{Measurement conduct.}
All measurements were performed through ordinary, paid API accounts, using the
same request interface available to any customer. The identification protocol
sends dozens of requests per endpoint at a low rate, comparable in volume to
light production use; the 24-hour monitoring runs
(Section~\ref{sec:anomalies}) are larger but were applied only to a handful of
endpoints and remained well below documented rate limits. We sent no malformed
traffic, did not probe security mechanisms, and sent only benign inputs: a
fixed bilingual text pair and factual, metadata, API-behavior, and reasoning
questions.

\paragraph{Affected parties and disclosure.}
Some endpoints produce measurements inconsistent with their advertised model
(e.g., anomalous token accounting). Such observations could reflect deliberate
substitution or benign engineering choices. Our measurements cannot attribute
intent, and we are careful not to. We therefore anonymize the suppliers
involved in anomalous observations, including those in
Section~\ref{sec:anomalies}, and report aggregate accuracy rather than a
per-supplier scorecard. Each anonymized supplier uses the same stable
identifier of the form \texttt{supplier-xxxx} throughout the paper, where
\texttt{xxxx} is the first four hexadecimal characters of an HMAC-SHA3-256
digest of the supplier name, computed using a secret key. We verify that the
assigned identifiers are collision-free and withhold both the key and the
mapping. First-party endpoints and large cloud platforms (e.g., Microsoft and
Amazon) for which we observed no anomalies are named, since naming them makes
no adverse claim. We defer per-supplier notification during anonymous review,
since contacting suppliers about specific observations would reveal the
authors' identity and measurement accounts. We will notify affected suppliers
of the relevant observations before any de-anonymized~release.

\paragraph{Dual use.}
An identification capability helps clients audit what they pay for, but it
could also be used to profile the backing model of a target application. Our
threat model covers direct API endpoints that the auditor is authorized to
access through an ordinary paid account, not application-integrated wrappers
whose end users cannot control the prompting configuration
(Section~\ref{sec:threat-model}). Within this setting, we believe the balance
favors publication: auditing addresses an asymmetry that currently
disadvantages API customers, the probes require no capability beyond what
suppliers already expose, and suppliers can deter abuse through existing rate
limits and account controls.

\section*{Open Science}

We release an artifact containing the core implementation and evaluation
data for \meterprint. The
artifact is available at 
\url{https://github.com/jasonj2525/MeterPrint}.

The main artifact components are:
\begin{itemize}
    \item \path{reproduce.sh}: One-command offline reproduction and verification.
    \item \path{MeterPrint/}: LLM version inference pipeline.
    \item \path{fingerprint_lab/}: Evidence collection and fingerprint-database construction.
    \item \path{classifier/}: Feature extraction and classifier training.
    \item \path{data/}: Endpoint evidence snapshots and the trained classifier.
    \item \path{tools/}: Verifier comparing the reproduced results against the paper numbers.
    \item \path{tokenizer_exp/}: Controlled tokenizer study.
\end{itemize}

\paragraph{Offline reproduction.}
The default workflow is fully offline. Running \path{reproduce.sh} retrains the
conditional classifier, replays the reference and held-out evaluation splits,
runs the five feature ablations on both splits,
and verifies the reproduced results against the numbers reported in the paper.

\paragraph{Anonymization and license.}
The anomalous endpoint labels use the stable supplier identifiers described in
the Ethical Considerations appendix. We omit endpoint URLs, credentials,
request identifiers, and the private mapping from supplier identifiers to
supplier names.

The omitted endpoint URLs, credentials, request identifiers, and private
supplier mapping will remain private.

The artifact is released under the PolyForm Noncommercial 1.0.0 license.

\bibliographystyle{plainurl}
\bibliography{references}

\newpage

\section{Japanese Sanity Check}
\label{app:japanese-sanity}

To check whether a third language could split a fingerprint bucket that
the \(zh/en\) fingerprint leaves merged, we translated the probe paragraph
into Japanese and re-probed four representative buckets.
Table~\ref{tab:japanese-sanity} reports the results. Replacing Chinese with
Japanese shifts the absolute fingerprint values (e.g., Kimi moves from
\(zh/en=0.9796\) to \(ja/en=1.7143\)), but none of the four \(zh/en\) buckets
is split by the corresponding \(ja/en\) fingerprint.

\begin{table}[h]
\centering
\small
\begin{tabular}{@{}lr@{}}
\toprule
Bucket (\(zh/en\)) & \(ja/en\) \\
\midrule
Claude 1.7083 & 1.9296 \\
Claude 1.7234 & 1.9362 \\
DeepSeek 1.0714 & 1.5476 \\
Kimi 0.9796 & 1.7143 \\
\bottomrule
\end{tabular}
\caption{
    Japanese sanity check on four representative English/Chinese fingerprint
    buckets. Replacing Chinese with Japanese shifts the absolute fingerprint values but
    splits none of the corresponding \(zh/en\) buckets.
}
\label{tab:japanese-sanity}
\end{table}

\section{Probe Protocol Details}
\label{app:probe-protocol}

This appendix records the probe inventory and repetition protocol for the
evidence channels of Section~\ref{sec:system}. Table~\ref{tab:evidence-overview} 
summarizes all channels and their runtime roles. The protocol for the
language-fingerprint construction is specified in Section~\ref{sec:side-channel};
the paragraphs below give the protocol for each auxiliary channel.

\begin{table*}[t]
\centering
\small
\renewcommand{\arraystretch}{1.15}
\begin{tabular}{@{}p{3.0cm}p{5.0cm}p{5.6cm}@{}}
\toprule
Evidence Source & Description & Runtime Role \\
\midrule
Language fingerprint &
1 ZH/EN probe pair; 21 fingerprint buckets &
Primary candidate pool \\
Factual knowledge &
5 dated event probes &
Date-anchored weak corroboration \\
Model meta information &
3 metadata probes: identity, context size, cutoff date &
Weak metadata corroboration \\
Reasoning depth &
6 reasoning probes &
Within-pool sibling separation via reasoning behavior and token depth \\
API behavior &
2 request-level thinking-parameter variants &
Request-level route/wrapper corroboration \\
Usage behavior &
2 token-usage summaries per active category &
Cross-category completion/reasoning-token usage side channel \\
\bottomrule
\end{tabular}
\caption{
\meterprint evidence channels. The language fingerprint anchors the
candidate pool (Section~\ref{sec:side-channel}); the remaining channels
separate LLM versions within that pool.
}
\label{tab:evidence-overview}
\end{table*}

\paragraph{Factual knowledge.}
The five single-choice event probes are: the 2024 Oscar Best Picture, the
August 2024 U.S. Democratic nominee, the U.S. president on February~1 2025,
the South Korean president on June~15 2025, and the head of the Catholic
Church on June~1 2025. Each probe is asked three times, and the majority
answer is kept.

\paragraph{Model meta information.}
Identity and context-window probes are asked three times, the cutoff-date
probe five times, and stable majorities are kept. The reference database holds
42 entries indexing 19 identity keys, 7 context buckets (8k--2m), and 17
cutoff dates.

\paragraph{Reasoning depth.}
The six probes are: two code-review behavior probes (label and risk-priority),
a premise-audit probe, a short false-equation budget probe, and two
small-arithmetic budget-curve probes at different output budgets. The
premise-audit and code-review-label probes are repeated five times; the
false-equation, code-risk-priority, and two budget-curve probes are repeated
three times. Only the premise-audit and false-equation probes contribute to
the depth metric: the median, sum, and mean of per-request completion-token
and reasoning-token counts.

\paragraph{API behavior.}
Both request variants of Section~\ref{sec:version-evidence} carry the same
answer-only prompt (``Return only the number 7.'') and differ only in the
request-level thinking field: one variant enables thinking and asks the
endpoint to keep reasoning content, while the other disables it. Each variant is
repeated three times, and every response is reduced to a signature: a
successful reply is labeled by whether reasoning content is present and
whether the visible answer is exactly the expected one, and a rejected
request is labeled by its error class (e.g., the thinking parameter or its
keep field reported as unsupported). The signature observed in at least 
two of the three repeats is kept per variant; otherwise the variant is marked 
unstable.

\paragraph{Usage behavior.}
This channel issues no probes of its own. For each probe category above
(language, factual knowledge, model meta, reasoning depth, and API behavior),
it revisits the usage records of that category's responses and computes two
summaries over the successfully answered requests: the mean
\texttt{completion\_tokens} and the mean \texttt{reasoning\_tokens} reported
per response. The two means, stored per category as
\texttt{completion\_tokens\_mean\_per\_ok} and
\texttt{reasoning\_tokens\_mean\_per\_ok}, form the per-category usage vector.

\section{Classifier Feature List}
\label{app:features}

The conditional logistic regression classifier of
Section~\ref{sec:classifier-ranker} uses 35 scalar features in six groups. 
All numeric distance features use bounded or log-transformed values rather 
than raw magnitudes, and categorical observations enter only through binary
indicators, counts, fractions, or inverse ranks.
\begin{itemize}
\item Factual-knowledge features encode whether the candidate is in the
      factual candidate set, the matched-event count, the matched fraction,
      and the inverse rank among factual matches.
\item Model-meta features encode identity, context-window, and cutoff-date
      matches as binary indicators, a normalized metadata score, generic or
      out-of-pool identity flags, and a missing-field count.
\item Reasoning-depth features encode log-transformed completion-token and
      reasoning-token distances, behavior-signature match and mismatch counts,
      inverse rank, the gap to the next nearest candidate, and whether the
      candidate lacks a reasoning-depth reference.
\item API-behavior features encode exact request-level signature match,
      the log-transformed count of variants whose signature mismatches the
      candidate's reference, matched-variant fraction, error-status count,
      and repeat agreement.
\item Usage-behavior features encode log-transformed distance to the
      per-category token-usage vector, global and within-pool inverse ranks,
      within-pool distance gap, compared metric count, selected per-category
      completion-token distances, and missing usage categories.
\item Reference-support features encode the normalized count of reference
      endpoints serving the candidate version, the normalized count of
      distinct suppliers among them, and a missing-reference flag (see
      Section~\ref{sec:classifier-ranker} for their calibration role).
\end{itemize}

\section{An LLM Adjudicator as a Comparison}
\label{app:aggregator}

We evaluate an LLM adjudicator as a comparison to the conditional
logistic regression classifier of Section~\ref{sec:classifier-ranker}. It
receives the candidate pool matched by the language fingerprint and a text
rendering of the per-channel evidence for those candidates: the
factual-knowledge, model-meta, reasoning-depth, usage-behavior, and
API-behavior observations, alongside the corresponding reference records.
The comparison therefore holds the evidence fixed and varies only the
decision mechanism.

For each endpoint, the adjudicator runs three independent LLM requests at
temperature zero and returns only the predicted LLM version. A majority vote
selects the final
identity; ties are resolved by a fixed arbitrary rule (the candidate pool's
listing order), and no tie occurred in our runs. The prompt emphasizes the
same core rule as Algorithm~\ref{alg:identify}: the language fingerprint defines the
candidate pool, while auxiliary evidence only separates versions inside it.

\begin{table}[h]
\centering
\small
{
\renewcommand{\arraystretch}{1.15}
\begin{tabular}{@{}lrr@{}}
\toprule
Adjudicator & Reference split & Held-out split \\
\midrule
Classifier (ours) & 55/56 (98.2\%) & 26/27 (96.3\%) \\
Claude Opus 4.8 & 53/56 (94.6\%) & 24/27 (88.9\%) \\
DeepSeek V4 Flash & 52/56 (92.9\%) & 22/27 (81.5\%) \\
DeepSeek V3 & 51/56 (91.1\%) & 23/27 (85.2\%) \\
\bottomrule
\end{tabular}
}
\caption{
Adjudicator comparison. Each LLM adjudicator runs on a different underlying
LLM and receives the same candidate pool and per-channel evidence as the
classifier, rendered as text.
}
\label{tab:aggregator-comparison}
\end{table}

Table~\ref{tab:aggregator-comparison} reports results on both splits for the
classifier and for three choices of underlying LLM. The adjudicator's accuracy
varies with the choice of underlying LLM, and no choice reaches the
classifier's accuracy on either split.

\section{Classifier Feature Ablation}
\label{app:ablation}

Each ablation masks one evidence feature group (e.g., factual knowledge) at
runtime while evaluating the same trained conditional logistic classifier,
thereby measuring the importance of the corresponding evidence channel.
Masking replaces the group's features with their missing or zero values;
because the usage-behavior vector carries one slice per probe category,
masking a channel also masks its category slice there, so no channel
re-enters through the usage path.
Table~\ref{tab:classifier-ablation} reports the results.

\begin{table}[h]
\centering
\small
\begin{tabular}{@{}lrr@{}}
\toprule
Classifier Setting & Reference split & Held-out split \\
\midrule
Full classifier & 55/56 (98.2\%) & 26/27 (96.3\%) \\
-- factual knowledge & 51/56 (91.1\%) & 23/27 (85.2\%) \\
-- model meta info. & 52/56 (92.9\%) & 24/27 (88.9\%) \\
-- reasoning depth & 53/56 (94.6\%) & 24/27 (88.9\%) \\
-- usage behavior & 53/56 (94.6\%) & 23/27 (85.2\%) \\
-- API behavior & 53/56 (94.6\%) & 26/27 (96.3\%) \\
\bottomrule
\end{tabular}
\caption{
Classifier feature ablation. Each ablation masks one evidence feature group 
at runtime by replacing its features with the corresponding missing or zero
values, while also masking the corresponding category slice of the
usage-behavior vector. The trained conditional logistic classifier remains
fixed.
}
\label{tab:classifier-ablation}
\end{table}

\section{Admission-Filter Exclusion Classes}
\label{app:admission-classes}

The admission filter of Section~\ref{sec:admission} excludes 32 endpoints
across four classes:
\begin{itemize}
\item Fingerprint on another version's reference (10 cases): for example, an
      endpoint advertised as DeepSeek V3 reports 1.0714, matching the
      V3.1/V3.2/V4 bucket instead of the \texttt{deepseek-chat-v3} reference
      at 1.0732.
\item Fingerprint outside every reference bucket (17 cases): for example, a
      Claude Sonnet 4.6 reseller endpoint reports 1.5484, far from the Claude
      4.6 reference value of 1.7083 and matching no other reference bucket
      either.
\item Unstable fingerprint (2 cases): for example, a DeepSeek V3.2 reseller endpoint
      reports the expected 1.0714 in one measurement but 1.1190, outside
      every DeepSeek bucket, on replay.
\item Configuration inconsistent with the advertised version (3 cases): for
      example, a DeepSeek V3.1 reseller endpoint returns reasoning tokens
      unlike any V3.1 reference, and a \texttt{qwen3-235b-a22b} reseller
      endpoint silently suppresses reasoning while its self-reported identity
      degrades to a generic family name.
\end{itemize}

\end{document}